\documentclass[letterpaper]{article}

\usepackage{aaai2027}
\usepackage[hyphens]{url}
\usepackage{graphicx}
\usepackage{natbib}
\usepackage{caption}
\usepackage{amsmath}
\usepackage{amssymb}
\usepackage{amsthm}
\usepackage{mathtools}

\usepackage{booktabs}
\usepackage{multirow}
\usepackage{array}

\usepackage{enumitem}

\newcommand{\Rbb}{\mathbb{R}}
\newcommand{\Ebb}{\mathbb{E}}
\newcommand{\Pbb}{\mathbb{P}}

\newcommand{\Wone}{W_1}                      %
\newcommand{\Dq}{D_q}                        %
\newcommand{\Bstar}{B^{*}}                   %
\newcommand{\Rstar}{R^{*}}                   %
\newcommand{\Lamtot}{\Lambda_{\mathrm{tot}}} %
\newcommand{\PsiOcc}{\Psi_n}                 %
\newcommand{\Khalf}{K_{1/2}}                 %
\newcommand{\Dout}{D_{\mathrm{out}}}         %
\newcommand{\dctx}{d_{\mathrm{ctx}}}         %

\newcommand{\Tok}{\tau}                      %
\newcommand{\Risk}{\mathcal{R}}              %
\newcommand{\Lcal}{\mathcal{L}}              %
\newtheorem{theorem}{Theorem}
\newtheorem{lemma}[theorem]{Lemma}
\newtheorem{corollary}[theorem]{Corollary}
\newtheorem{proposition}[theorem]{Proposition}

\theoremstyle{remark}
\newtheorem{remark}[theorem]{Remark}

\newif\ifinlineappendix
\inlineappendixfalse
\inlineappendixtrue

\title{The Price of a Vocabulary: Finite-Sample Laws for Time-Series Tokenization}
\author{
    Lining Hu,
    Ting Liu\corresponding,
    Yuzhuo Fu\corresponding
}
\affiliations{
    School of Electronic Information and Electrical Engineering, Shanghai Jiao Tong University, Shanghai, China\\
    ring.hu@sjtu.edu.cn, louisa\_liu@sjtu.edu.cn, yzfu@sjtu.edu.cn
}

\begin{document}
\maketitle

\begin{abstract}
Tokenized time-series foundation models quantize continuous values into a
finite vocabulary before sequence modeling.  We develop a
finite-sample theory of how large that vocabulary should be,
separating input resolution (how finely history is read) from output
resolution (how finely forecasts are stated).  The central difficulty
is that the vocabulary also partitions the training sample across
discrete contexts: a worst-case analysis charges for every
representable context, yet real series occupy only a small, nonuniform
fraction.
Our Wasserstein risk bound charges instead for \emph{occupancy}---how
often each context actually occurs---with rate-matching lower bounds,
and balancing estimation against distortion yields, for fixed-range
scalar grids, the vocabulary scaling law
$\Bstar\asymp n^{1/(d+2)}$, where $d$ is the occupancy dimension of
the context stream.  A second theorem prices the output side:
estimators that reserve a fixed prior mass on every output cell
regardless of the data admit a finite optimal output vocabulary
growing as the square root of the label count.  Both laws are scaling
forms for the stated estimators, with constants that need
calibration; that trained softmax heads---whose probabilities are
positive on every cell, which need not amount to a fixed per-cell
prior---obey the output-side law is a hypothesis we test, not a
consequence of the theorems.
Occupancy-based selection recovers the oracle
vocabulary in 30 of 30 synthetic runs where nominal context counting
incurs up to $72\%$ median regret.  Across eight datasets and two
architectures trained from scratch, coarse input vocabularies match or
improve the continuous ranked probability score (CRPS) on seven of
eight datasets (by up to $21\%$), the finest
output vocabulary is best on only one, and nine pretrained forecasters
tolerate inputs discretized to $512$--$1024$ bins.
Supervising every position rather than only the last lowers the
fine-output penalty on six of eight datasets by point estimate (three
nominally significant, one significantly reversed) and moves the best
tested output vocabulary up on three datasets and down on none.
\end{abstract}

\begin{links}
    \link{Code}{https://github.com/Ringhu/price-of-a-vocabulary}
\ifinlineappendix
    \par\textbf{Extended version} of the AAAI-27 paper (same main text).
\else
    \link{Extended version}{https://arxiv.org/abs/2612.XXXXX}
\fi
\end{links}

\section{Introduction}\label{sec:intro}

\begin{figure*}[t]
\centering
\includegraphics[width=0.95\textwidth]{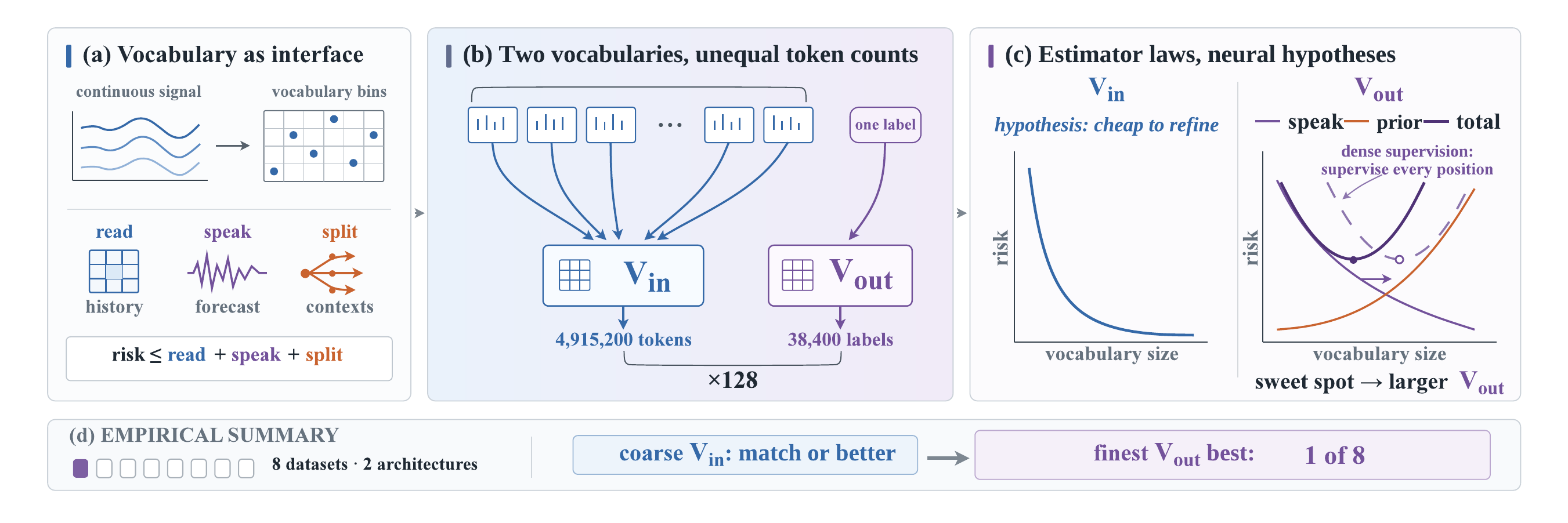}

\caption{Overview.  \textbf{(a)}~A vocabulary sets how finely a
forecaster \emph{reads} its history, \emph{speaks} its forecast, and
\emph{splits} the training set across contexts; Theorem~\ref{thm:T1}
prices all three.  \textbf{(b,\,c)}~Every position feeds the input
grid but only one label per window feeds the output grid ($\times$128
token occurrences here, not effective samples).  For count-table
estimators with per-cell priors the output grid has a finite optimum
(Theorem~\ref{thm:TO1}); cheap input refinement and an optimum that
moves with supervision are hypotheses for trained networks
(schematic).
\textbf{(d)}~Empirical summary (Section~\ref{sec:experiments}).}

\label{fig:hero}
\end{figure*}

Foundation models for time series quantize real values into a finite
token vocabulary before applying a sequence
model~\citep{ansari2024chronos,totem2024,gotz2025motifbpe,
masserano2025wavetoken}.  That vocabulary is usually treated as an
engineering preprocessor; we argue it is a statistical interface
(Figure~\ref{fig:hero}a), simultaneously setting how precisely a model
can \emph{say}, how precisely it can \emph{read},
and---least visibly---how a finite training set is divided among
discrete context states.  A useful theory must price all three effects
in the metric comparing forecast distributions on the real line:
Wasserstein distance.

For intuition, consider forecasting temperature from past readings
stored as discrete levels.  Coarse input levels merge histories that
call for different forecasts (input coarsening); finer ones leave
fewer training examples per history (occupancy); coarse output levels
round the forecast itself (output distortion).  Our first theorem
bounds the sum of these costs; our second shows that whether finer
output levels are free depends on how output probabilities are
estimated.  Both are proven for count-table estimators; for trained
networks they are hypotheses, tested in
Section~\ref{sec:experiments}.

A first analysis might charge for every row of a transition table with
$B^k$ rows---one per representable length-$k$ context over $B$
bins---and relax ordered Wasserstein error to categorical $\ell_1$.  That route misses two structural facts: a time
series visits only a small, highly nonuniform subset of its nominal
contexts, and on an ordered output grid the per-context Wasserstein
error is controlled through cumulative probabilities, with no factor
growing in the output vocabulary.

We instead charge for occupancy,
$\PsiOcc(\pi)=\sum_z\pi_z\Ebb(N_z+1)^{-1/2}$, with
$N_z\sim\mathrm{Bin}(n,\pi_z)$ the number of times context $z$ appears
among $n$ training pairs.  For i.i.d. context--target pairs, our main
theorem bounds the expected $\Wone$ risk by three separable
terms: output distortion, Lipschitz-weighted input coarsening, and an
occupancy term $4R_{\mathrm{out}}\PsiOcc(\pi)$, with $\pi$ the law of
the discretized context and
$R_{\mathrm{out}}$ the output clipping radius (targets may exceed it;
that error is charged to distortion).  Occupancy admits
the global bound $\PsiOcc(\pi)\le\min\{1,\sqrt{\Khalf/(n+1)}\}$ with
$\Khalf=(\sum_z\sqrt{\pi_z})^2$, and balancing it against distortion
yields the vocabulary
law $\Bstar\asymp n^{1/(d+2s)}$, where $s$ is the distortion decay
order ($s{=}1$ for fixed-range scalar grids) and $d$ is the occupancy
dimension of the context stream---the growth exponent of $\Khalf$
under grid refinement, not the nominal dimension.

The bound separates the two grids: input resolution determines occupancy
and hence estimation difficulty, output resolution determines
distortion, and for an estimator smoothing the empirical table with
one unit of total prior mass, the estimation constant is uniform in
the output vocabulary.  Our second theorem shows this uniformity
hinges on the prior normalization.
Estimators that place fixed prior mass $\alpha$ on \emph{every} output
cell---add-$\alpha$ smoothing, the categorical default---pay a
spurious-mass penalty $2R\,\alpha V/(m+\alpha V)$ on $V$ ordered cells
spanning $[-R,R]$, against a label budget of $m$, and balancing it
against distortion gives an \emph{interior}
output optimum $B^{*}_{\mathrm{out}}\asymp\sqrt{m/(2\alpha)}$.  For these
estimators the two grids therefore obey different scaling forms: the
input grid is priced by occupancy against the number of
context--target pairs, the output grid by prior mass against the
number of labels in a context.  In sequence models every position
supplies an input token but each window only one label, a gap of the
context length (Figure~\ref{fig:hero}b); this counts token
occurrences, not effective samples, and trained heads need not carry a
fixed per-cell prior.  We therefore treat the two-sided form as a
\emph{hypothesis} about trained forecasters---input refinement costs
little, the best output vocabulary is finite and responds to
supervision (Figure~\ref{fig:hero}c)---and test it in
Section~\ref{sec:experiments} (Figure~\ref{fig:hero}d).

Our contributions are threefold:

\begin{enumerate}[leftmargin=1.3em,itemsep=1pt]
\item \textbf{Occupancy theory in native $\Wone$.}
  The dual-grid bound of Theorem~\ref{thm:T1} with explicit constants and
  unseen-context coverage; the $\Khalf$ corollary and
  the occupancy-dimension vocabulary law; and lower bounds showing
  that the estimation and coarsening channels are rate-sharp.

\item \textbf{A two-sided scaling form for vocabulary design.}
  For per-cell priors, a spurious-mass penalty with matching lower bound
  and interior optimum $B^{*}_{\mathrm{out}}\asymp\sqrt{m/(2\alpha)}$;
  combined with the vocabulary law, scaling forms in which each grid
  is priced against its own sample count, with constants that need
  calibration---for trained networks, a hypothesis.

\item \textbf{Trained-forecaster evidence, with its boundary.}
  Occupancy-based selection recovers the oracle vocabulary where
  nominal counting incurs up to $72\%$ median regret; in a factorial
  over independent vocabularies the finest tested output is best on
  one of eight datasets; dense supervision lowers the fine-output penalty on six of
  eight by point estimate (three nominally significant, one
  significantly reversed).  The coarse-vocabulary preference is
  nominally significant on five of eight datasets in replication,
  grows with rollout horizon on the two largest, appears as input
  tolerance in nine pretrained forecasters, and concentrates in
  from-scratch training.
\end{enumerate}

\paragraph{Scope.}
The main theorem is one-step
with independent context--target pairs;
$\beta$-mixing trajectories enter via thinning with an explicit
coupling remainder.  The add-$\alpha$ family is an
estimator-level model: whether trained heads carry fixed per-cell
prior mass is not identified by our experiments.  Rich
representations and multi-step rollouts are system-level tests outside
the theorems.  Proofs, protocols, and further experiments are in Appendices~A--H of
the extended version.

\section{Related Work}\label{sec:related}

\paragraph{Quantization and Wasserstein approximation.}
High-resolution quantization theory characterizes optimal codepoint densities
and distortion rates~\citep{zador1982asymptotic,bucklew1982companding,
gray1998quantization,graf2000foundations}; the main theorem adds what that literature does not price:
the tokenizer introducing distortion also allocates observations
across contexts.

\paragraph{Conditional estimation, occupancy, and lower bounds.}
Histogram estimators balance cell diameter against samples per
cell~\citep{nobel1996histogram}, with Assouad constructions giving the
Lipschitz minimax rates~\citep{tsybakov2009nonparametric}.  We retain
the actual context distribution instead: $\PsiOcc$ is an exact
binomial occupancy functional with a missing-mass unseen-context
term~\citep{good1953population,mcallester2000convergence} and a global
envelope governed by the order-$1/2$ R\'enyi
entropy~\citep{renyi1961measures}, while the ordered output axis is
controlled through the empirical
CDF~\citep{bobkov2019onedim,fournier2015rate}, removing an otherwise
spurious output-vocabulary factor.

\paragraph{Time-series tokenization.}
Symbolic discretization predates neural forecasters: SAX assigns
equiprobable Gaussian bins~\citep{lin2007sax}.
Neural forecasters build the vocabulary by scaled uniform binning
(Chronos; \citealp{ansari2024chronos}), learned vector-quantized codes
(TOTEM, \citealp{totem2024}; stacked hierarchically by
HDT, \citealp{feng2025hdt}), motif compression
(Motif-BPE; \citealp{gotz2025motifbpe}), or wavelet-coefficient
tokenization (WaveToken; \citealp{masserano2025wavetoken}).
Small-vocabulary studies report empirical gains at sizes below
4096~\citep{smallvocab2025}.  In language modeling,
\citet{huang2025overtokenized} decouple input and output vocabularies
and find that the two sides respond differently to scaling; that
precedent is empirical, and we add a finite-sample account for ordered
scalar grids.  A parallel line patches continuous
values and regresses quantiles~\citep{das2024timesfm}; with no output
vocabulary there, the output-side experiments of
Sections~\ref{sec:exp-dualgrid}--\ref{sec:exp-masking} require models
we train ourselves.
Rate-distortion
views~\citep{geoalign2025,gersho1991vector,msdformer2025} treat
compression geometry alone; our risk couples compression with
estimation.  Fourier Head~\citep{gillman2025fourier} and related
fixed-basis outputs reduce context-dependent output statistics; our controlled comparison of head types is inconclusive (Appendix~D).
Subword-vocabulary theory prices analogous growth for discrete
sources~\citep{gastaldi2025foundations,rajaraman2024tokenization,tao2024vocabulary}.

\section{Setup and Risk Decomposition}\label{sec:setup}

\subsection{Setting and Dual-Grid Tokenization}\label{sec:setting}

Let $H=(X_{t-k+1},\ldots,X_t)\in\Rbb^k$ and $Y=X_{t+1}\in\Rbb$.  The main
theorem uses $n$ independent draws $(H_r,Y_r)$ from the stationary joint
law and an independent test pair; this isolates the statistical price
of tokenization, dependent trajectories entering only through a thinned
estimator.  We assume the
conditional law $P_h:=\Lcal(Y\mid H=h)$ is coordinatewise
Wasserstein-Lipschitz, $\Wone(P_h,P_{h'})\le\sum_i\lambda_i|h_i-h_i'|$, and
write $\Lamtot=\sum_i\lambda_i$.  For linear $\mathrm{AR}(k)$ with
additive noise the $\lambda_i$ are the coefficient magnitudes.

Input lag $i$ has a quantizer--dequantizer pair
$(q_{\mathrm{in},i},d_{\mathrm{in},i})$; the target has an \emph{independent}
pair $(q_{\mathrm{out}},d_{\mathrm{out}})$.  This separation is the structural
point: the input grid controls context occupancy, the output grid controls
output distortion.  Each scalar grid has $B$ interior cells on $[-R,R]$ plus
two overflow tokens dequantized to $\pm R$, so the total vocabulary is
$V=B+2$; $R$ is a clipping radius ($R_{\mathrm{out}}$ for the output
grid).  Only dequantized values are bounded: targets may fall outside
the range, an error charged to the tail term $T(R)$ below.  The input context is
$Z=(q_{\mathrm{in},1}(H_1),\ldots,q_{\mathrm{in},k}(H_k))$ with
$\pi_z=\Pbb(Z=z)$, and $D_{\mathrm{in},i}$, $\Dout$ denote the mean
absolute quantize--dequantize errors of the input and output grids.  Write
$\bar P_z=\Ebb[P_H\mid Z=z]$ for the context-averaged conditional law
and $p_z=q_{\mathrm{out}\#}\bar P_z$ for its output tokenization.
Inside
context $z$ we estimate $p_z$ by the add-constant
smoothed table $\widehat p_{zj}=(N_{zj}+1/V_{\mathrm{out}})/(N_z+1)$,
where $N_{zj}$ counts output token $j$ among the $N_z$ samples in
context $z$; the smoothing prior has total mass one, and the forecast is
$\widehat P_Z=d_{\mathrm{out}\#}\widehat p_Z$ with risk
$\Risk_n=\Ebb\Wone(P_H,\widehat P_Z)$.  This risk dominates the excess
CRPS~\citep{gneiting2007crps}
of the forecast ($\int(F_Q-F_P)^2\le\int|F_Q-F_P|$ for CDFs $F_Q,F_P$), so all bounds transfer to
the proper score of our real-data protocol.

The finite-sample complexity measure is not the nominal table size but
the occupancy functional
$\PsiOcc(\pi)=\sum_z\pi_z\,\Ebb(N_z+1)^{-1/2}$ with
$N_z\sim\operatorname{Binomial}(n,\pi_z)$, which weights each
conditional-table row by its test probability and accounts for unseen
contexts automatically.

\subsection{Risk Decomposition}\label{sec:decomposition}

Three lemmas control the three error channels; the two distortion lemmas, this section's proofs, and extensions to insufficient memory and $\beta$-mixing data are in Appendix~A; Appendix~E checks the bound numerically.
Output quantization costs at most half the widest interior cell plus
the tail mass $T(R)=\Ebb(|Y|-R)_+$ ($R/B+T(R)$ for $B$ uniform cells);
history coarsening costs at most twice the Lipschitz-weighted sum of
input distortions.  The new ingredient is the estimation
channel, whose constant is \emph{uniform in the output vocabulary}
because the $\Wone$ error of an ordered grid is controlled through
cumulative probabilities.

\begin{lemma}[Native-$\Wone$ table estimation]\label{lem:L4}
For i.i.d. pairs and the smoothed table estimator,
$\Ebb\sum_z\pi_z\Wone(d_{\mathrm{out}\#}\widehat p_z,d_{\mathrm{out}\#}p_z)
\le4R_{\mathrm{out}}\PsiOcc(\pi)$.
\end{lemma}

\begin{theorem}[Dual-grid risk bound]\label{thm:T1}
Under the preceding assumptions, if $H$ contains the full $k$-lag memory of
the conditional law, then
\begin{equation}\label{eq:T1}
 \boxed{
 \Risk_n
 \le \Dout
 +2\sum_{i=1}^k\lambda_iD_{\mathrm{in},i}
 +4R_{\mathrm{out}}\PsiOcc(\pi).}
\end{equation}
For a stationary \emph{tied} uniform grid---one uniform grid shared by
all lags and the output---the right side specializes to
$(1+2\Lamtot)\{R/B+T(R)\}+4R\PsiOcc(\pi)$.
\end{theorem}

Two consequences follow.  The estimation term depends on $\pi$ only
through the \emph{input} grid, so input and output resolution are
distinct design variables; and refining the output grid reduces
$\Dout$ at no charge to the estimation term, so this total-mass-one
estimator licenses a fine output grid with a coarse input grid.
Section~\ref{sec:twosided} shows that this uniformity hinges on the
prior normalization, and Section~\ref{sec:experiments} tests the
pattern in trained forecasters.

An adaptive refinement replaces $4R_{\mathrm{out}}$ per context by
$\sqrt2\,J(p_z)+2R_{\mathrm{out}}$, where
$J(p)=\sum_{j<V}(t_{j+1}-t_j)\sqrt{F_j(1-F_j)}\le R_{\mathrm{out}}$
---dequantized points $t_j$, CDF values $F_j$---is small for concentrated conditionals.

The occupancy functional admits a global bound with no
minimum-probability or dense-occupancy assumption.

\begin{corollary}[Global occupancy bound]\label{cor:Khalf}
Let $\Khalf=(\sum_z\sqrt{\pi_z})^2$, the exponential of the R\'enyi
entropy of order $1/2$~\citep{renyi1961measures}; when a family of
grids indexed by resolution $B$ is considered we write $\Khalf(B)$.
For every $n$ and every $\pi$,
\begin{equation}\label{eq:Khalf}
 \PsiOcc(\pi)\le\min\bigl\{1,\sqrt{\Khalf/(n+1)}\bigr\}.
\end{equation}
\end{corollary}

\subsection{Sharpness}\label{sec:lower-bounds}

The estimation and input-coarsening channels are individually
unimprovable in rate; the two lower bounds apply to different
parameter classes and do not imply an additive lower bound (complete Assouad constructions after \citealp{tsybakov2009nonparametric}: Appendix~B).

\begin{proposition}[Discrete matching-table lower bound]
\label{prop:lower-discrete}
Let $Z$ be uniform on $M$ context IDs and $Y\in\{-R,+R\}$.  Any estimator
seeing only $n$ context--target pairs has worst-case risk at least
$(R/12)\min\{1,\sqrt{M/n}\}$.  The occupancy term is therefore worst-case
sharp on a discrete conditional table.
\end{proposition}

\begin{proposition}[Continuous Lipschitz lower bound]
\label{prop:lower-lipschitz}
Let the context vector $X\in[0,1]^k$ have density bounded above and
below by positive constants,
and let $\mathcal P(L,R)$ be the class of conditional laws on $\{-R,+R\}$
whose map $x\mapsto P_x$ is $\Wone$-Lipschitz with constant at most
$L\le c_kR$, for a dimensional constant $c_k$.
Then the minimax risk is
$\gtrsim\max\{Rn^{-1/2},\,L^{k/(k+2)}R^{2/(k+2)}n^{-1/(k+2)}\}$.
\end{proposition}

The parametric floor comes from spatially constant laws and dominates
for $n\le(R/L)^2$; under $L\asymp R$ the bound reads
$\gtrsim Rn^{-1/(k+2)}$, and a tokenized histogram attains the rate
in both regimes.

\section{Two Design Laws}\label{sec:laws}

\subsection{Occupancy Sets the Vocabulary Size}\label{sec:vocab}

Theorem~\ref{thm:T1} does not charge for every nominal row of a $B^k$
transition table; it charges for the rows actually occupied under
$\pi$, a distinction captured by $\Khalf(B)$.  Here $B$ is the
resolution of the occupancy-driving (input) grid; the output grid
alone enters through distortion, never through $\Khalf$.
Balancing a distortion profile $D(B)$ against the estimation envelope
$4R\sqrt{\Khalf(B)/(n+1)}$ of Corollary~\ref{cor:Khalf} gives the
vocabulary law; write $g_n(B)$ for this two-term objective.

\begin{figure}[t]
\centering
\includegraphics[width=0.95\columnwidth]{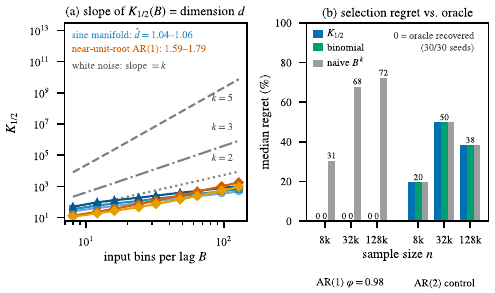}
\caption{Reading the vocabulary law off data.  \textbf{(a)}~On
log--log axes the slope of $\Khalf(B)$ estimates the occupancy
dimension $d$ of Corollary~\ref{cor:C1}: a one-dimensional (sine) context
manifold gives $1.04$--$1.06$ at every nominal $k\in\{2,3,5\}$,
near-unit-root AR(1) ($\varphi\in\{0.98,0.995\}$) gives $1.59$--$1.79$ at $k{=}2$
(finite-resolution slopes; asymptotic dimension $2$), and white noise
gives the full $k$ (gray).
\textbf{(b)}~Selecting $B$ by occupancy recovers the oracle in 30 of
30 seeds; nominal $B^k$ counting incurs up to $72\%$ median regret; on
the AR(2) control all selectors coincide at $20$--$50\%$.}
\label{fig:bexp}
\end{figure}

\begin{corollary}[Occupancy-dimension vocabulary law]\label{cor:C1}
Let $D(B)\asymp B^{-s}L_D(B)$ and $\Khalf(B)\asymp B^dL_K(B)$ be regularly
varying with $s>0$, $d\ge0$ and $L_D,L_K$ slowly varying, with truncation
radii fixed or slowly varying and the relevant envelopes eventually
monotone.  Then, up to slowly varying factors,
\begin{equation}\label{eq:Bstar}
 \boxed{\Bstar\asymp n^{1/(d+2s)},\qquad
        g_n(\Bstar)\asymp n^{-s/(d+2s)}.}
\end{equation}
\end{corollary}

For fixed-range scalar quantization $s=1$.  Writing $\dctx$
for the growth exponent
of $\Khalf(B)$---the log--log slope of Figure~\ref{fig:bexp}a---the
specialization $\Bstar\asymp n^{1/(\dctx+2)}$ requires regular
variation~\citep{bingham1987regular} or a two-sided power
envelope.  A context density bounded above
and below on a compact support, under a product
grid of cell diameter $\asymp1/B$, gives $d=k$ and $\Bstar\asymp n^{1/(k+2)}$
(Proposition~\ref{prop:lower-lipschitz}'s exponent).  For arbitrary
occupancy patterns we make no power-law claim: $B$ is
chosen by minimizing the bound or its cross-fitted estimate.

\paragraph{Occupancy-based selection beats nominal counting.}
\looseness=-1
On a controlled AR benchmark whose population-risk-minimizing
vocabulary (the oracle) is computable,
minimizing the bound with either the $\Khalf$ or the exact binomial
envelope recovers the oracle in 30 of 30 seeds, while the nominal
count $B^k$ selects too-small vocabularies, with median regret up to
$72\%$ (Figure~\ref{fig:bexp}b); on an AR(2) control where occupancy
tracks the nominal count, the selectors coincide (at $20$--$50\%$
median regret).

\paragraph{A calibrated selector.}
\looseness=-1
For tied grids the envelope minimizer over $B$ coincides with that of
$\{R/B+T(R)\}+c\,R\,\PsiOcc(\pi)$ for $c=4/(1+2\Lamtot)$.  The practical
selector plugs in cross-fitted
occupancy~\citep{chernozhukov2018double} and distortion estimated
without reading test scores, with the constant calibrated once on an
independent controlled problem ($\widehat c=0.1$): agreement with
the theory lies in the functional form, not the constant.  On 107 real
series (ETTh1, Electricity, Traffic) the selector attains $3.3\%$
median CRPS regret against the per-series best vocabulary; the theoretical
constant raises it to ${\approx}62\%$.

\subsection{Input and Output Grids Are Different Objects}
\label{sec:twosided}

The bound splits the two grids---input charged through occupancy, output
through distortion---and in sequence models they also receive
\emph{different numbers of token occurrences}: every context position
supplies an input token, each window one label, so the input stream is
larger by the context length $\ell$.  The total-mass-one prior of
Theorem~\ref{thm:T1} removes any charge for output resolution;
estimators placing fixed mass $\alpha$ on \emph{every} cell pay for
it.

\begin{theorem}[Per-cell priors price the output grid]\label{thm:TO1}
Fix a context with $m$ observed labels (context index dropped,
$d=d_{\mathrm{out}}$) and let
$\widehat p^{(\alpha)}_j=(N_j+\alpha)/(m+\alpha V)$ on $V$ ordered cells
whose dequantized support spans $[-R,R]$.  Then
\begin{equation}\label{eq:TO1}
 \Ebb\,\Wone(d_{\#}\widehat p^{(\alpha)},d_{\#}p)
 \;\le\;2R\,\frac{\alpha V}{m+\alpha V}
 \;+\;\frac{\sqrt2\,J(p)}{\sqrt{m+1}},
\end{equation}
and the first term is necessary: a point mass at an extreme cell forces
$\Ebb\,\Wone\ge(R/8)\,\alpha V/(m+\alpha V)$ for $V\ge4$.  Adding output
distortion $R/B$ with $V\asymp B$ and minimizing over $B$ gives an
interior optimum $B^{*}_{\mathrm{out}}\asymp\sqrt{m/(2\alpha)}$,
increasing in the label budget $m$ and decreasing in the prior mass
$\alpha$.
\end{theorem}

Free output refinement thus hinges on the prior normalization, and
combining Corollary~\ref{cor:C1} (input) with Theorem~\ref{thm:TO1}
(output) yields a two-sided scaling form.

\begin{corollary}[Two-sided scaling]\label{cor:twosided}
Let the input grid be fit from $n_{\mathrm{ctx}}$ independent
context--target pairs with occupancy dimension $d$, and the output
grid from $n_{\mathrm{lab}}$ labels in a context under add-$\alpha$
smoothing.  Up to slowly varying factors,
\begin{equation}\label{eq:twosided}
 B^{*}_{\mathrm{in}}\asymp n_{\mathrm{ctx}}^{1/(d+2)},
 \qquad
 B^{*}_{\mathrm{out}}\asymp\sqrt{n_{\mathrm{lab}}/(2\alpha)}:
\end{equation}
each grid scales with its own sample count, and the constants require
calibration.
\end{corollary}

\looseness=-1
Carrying this to sequence models is a hypothesis, not a corollary.  We
tentatively identify $n_{\mathrm{ctx}}$ with input-token occurrences
and $n_{\mathrm{lab}}$ with supervised labels, so
$n_{\mathrm{ctx}}/n_{\mathrm{lab}}=\ell\approx10^2$; but occurrences
in overlapping windows are dependent, and the ratio counts tokens, not
effective samples.  Theorem~\ref{thm:TO1}'s $m$ counts labels within
one discrete context and $\alpha$ is a fixed per-cell pseudocount;
with shared representations a label informs many contexts, so neither
quantity has an identified counterpart in a trained softmax head.  In
a synthetic AR(1) diagnostic, the mass trained heads place on cells of
true probability below $10^{-6}$ grows as about $V^{0.45}$ (seed
interval $[0.41,0.49]$ on one series), where a fixed-total prior predicts no growth and a fixed per-cell
prior growth $\propto V$; a rule fixed in advance reads this as
distinguishing neither.  Three
hypotheses are tested.  (i)~Refining the input grid costs little over
wide ranges.  (ii)~The best output vocabulary is interior and
data-dependent.  (iii)~Densifying supervision---scoring every
position, ${\approx}\ell$ times more labels---shrinks the relative
fine-output penalty and moves the best output vocabulary upward, never
downward.

\looseness=-1
Within the estimator class, simulated risk surfaces on four synthetic processes put every free-grid minimum
at coarser input than output resolution, untied grids beating
the best tied vocabulary by $14.8$--$37.5\%$.
\begin{table*}[!tp]
\centering
\caption{Dual-grid factorial (eight datasets, two scratch architectures, five seeds).  Columns 2--4, 6--8: median normalized CRPS at $V_{\mathrm{in}}{=}256$; bold = row best (point estimate).  Markers: fixed output-only tests against $(256,4096)$ ($95\%$ channel-cluster bootstrap, no reselection); $\dagger$ = coarser output significantly better, $\ddagger$ = also after Benjamini--Hochberg adjustment over that architecture's $24$ tests, $\circ$ = significantly worse.  Excess = CRPS excess (\%) of $V_{\mathrm{out}}{=}4096$ over the row best: descriptive, no interval.  Right: at $V_{\mathrm{out}}{=}1024$, CRPS change (\%) from refining the \emph{input} grid $256\to4096$ with $95\%$ interval (positive = coarse input better; bold = excludes zero).  ETT datasets have seven channels, so an estimate can coincide with an interval end.}
\label{tab:p18}
\footnotesize
\begin{tabular}{@{}l@{\hspace{7pt}}c@{\hspace{7pt}}c@{\hspace{7pt}}c@{\hspace{7pt}}c@{\hspace{7pt}}c@{\hspace{7pt}}c@{\hspace{7pt}}c@{\hspace{7pt}}c@{\hspace{7pt}}c@{\hspace{7pt}}c@{}}
\toprule
& \multicolumn{4}{c}{Encoder--decoder, $V_{\mathrm{out}}=$} & \multicolumn{4}{c}{Decoder-only, $V_{\mathrm{out}}=$} & \multicolumn{2}{c}{Cost of fine input (\%)} \\
\cmidrule(lr){2-5}\cmidrule(lr){6-9}\cmidrule(l){10-11}
Dataset & 256 & 1024 & 4096 & excess & 256 & 1024 & 4096 & excess & enc--dec & dec-only \\
\midrule
ETTh1 & 0.524 & \textbf{0.516}$^{\ddagger}$ & 0.565 & 9.5 & 0.261 & \textbf{0.259}$^{\dagger}$ & 0.282 & 9.3 & $+0.1$ [$-0.2$, $+0.4$] & $\mathbf{+17.5}$ [$+0.9$, $+17.5$] \\
ETTh2 & \textbf{0.471}$^{\ddagger}$ & 0.492$^{\ddagger}$ & 0.532 & 13.0 & 0.180 & \textbf{0.175} & 0.182 & 4.0 & $\mathbf{+2.1}$ [$+1.2$, $+8.5$] & $+13.5$ [$-3.2$, $+13.5$] \\
ETTm1 & \textbf{0.469} & 0.504$^{\ddagger}$ & 0.548 & 16.8 & 0.187 & \textbf{0.183} & 0.192 & 4.5 & $\mathbf{+0.5}$ [$+0.1$, $+0.5$] & $+7.2$ [$-1.2$, $+17.0$] \\
ETTm2 & 0.429$^{\ddagger}$ & \textbf{0.426} & 0.445 & 4.5 & \textbf{0.138} & 0.141 & 0.140 & 1.6 & $\mathbf{+2.0}$ [$+2.0$, $+13.7$] & $+15.7$ [$-12.2$, $+18.4$] \\
electricity & 0.671$^{\ddagger}$ & \textbf{0.655}$^{\ddagger}$ & 0.714 & 9.0 & 0.199 & \textbf{0.179} & 0.182 & 1.3 & $+0.3$ [$-0.7$, $+0.9$] & $+1.4$ [$-3.1$, $+23.6$] \\
traffic & \textbf{0.787}$^{\ddagger}$ & 0.804$^{\ddagger}$ & 0.900 & 14.3 & 0.254$^{\ddagger}$ & \textbf{0.247}$^{\ddagger}$ & 0.292 & 18.0 & $-0.2$ [$-0.8$, $+0.9$] & $\mathbf{+21.4}$ [$+9.2$, $+34.9$] \\
weather & \textbf{0.276} & 0.284 & 0.310 & 12.5 & 0.079 & \textbf{0.070} & 0.118 & 67.6 & $\mathbf{+3.3}$ [$+0.2$, $+9.3$] & $+17.4$ [$-36.9$, $+39.5$] \\
exchange\_rate & 0.360$^{\circ}$ & 0.232$^{\circ}$ & \textbf{0.213} & 0.0 & 0.375$^{\circ}$ & 0.143$^{\circ}$ & \textbf{0.125} & 0.0 & $\mathbf{-4.2}$ [$-4.8$, $-3.6$] & $\mathbf{-41.4}$ [$-45.9$, $-33.3$] \\
\bottomrule
\end{tabular}
\end{table*}

\paragraph{Truncation and companding.}\label{sec:truncation}
The distortion term recovers two classical reconstruction rules~\citep{zador1982asymptotic,gersho1991vector}---tail probability
$1/B$ outside the range and codepoint density $\propto\sqrt f$ for marginal density
$f$---with finite-sample corrections;
Gaussian-type tails give slowly varying radii, leaving
Corollary~\ref{cor:C1}'s exponent unchanged (Appendix~C).

\section{From Count Tables to Trained Forecasters}\label{sec:experiments}

\looseness=-1
Read as a hypothesis about trained networks, the two-sided form
predicts cheap input refinement, an interior output optimum, and an
output-side penalty that responds to supervision; we test all three,
then locate the boundary of the effect.  Unless
noted, models are trained from random initialization with independent
vocabularies, scored by CRPS per channel (normalized by train-split
mean absolute deviation)~\citep{gneiting2007crps}, and compared with
channel-cluster bootstrap intervals (seeds averaged per channel, then
channels resampled; 10k replicates,
95\%)~\citep{efron1993bootstrap,cameron2008clusterbootstrap}.
Intervals and significance statements are unadjusted;
Table~\ref{tab:p18} additionally marks significance after
Benjamini--Hochberg adjustment~\citep{benjamini1995fdr} over the 24
tests of each architecture.  The four ETT datasets come from two
physical sources, so the eight datasets are fewer than eight independent replications.  Appendix~F holds protocols, seeds, full grids, and per-model tables; Appendix~D the output-head and selection controls; Appendix~H all fixed-contrast tests and the data-scale control.

\subsection{A Factorial over Independent Vocabularies}
\label{sec:exp-dualgrid}

\looseness=-1
We train models over the full $3\times3$ grid
$(V_{\mathrm{in}},V_{\mathrm{out}})\in\{256,1024,4096\}^2$ on eight
standard forecasting
datasets~\citep{zhou2021informer,lai2018modeling,wu2021autoformer}, five
seeds per cell, under two architectures with an otherwise identical
recipe: a Chronos-lineage encoder--decoder
model~\citep{ansari2024chronos} and a matched-size decoder-only causal
language model~\citep{radford2019language} ($3.3$--$5.3$M parameters).
Independent vocabularies enter through segmented embedding tables
(disjoint token-ID ranges) with logits masked to the output segment;
vocabulary size thus co-varies with parameter count, so every contrast
in Table~\ref{tab:p18} includes a head-size difference, whose main
effect Section~\ref{sec:exp-masking} cancels.  Table~\ref{tab:p18}
reports the coarse-input row.

\paragraph{The finest tested output grid is suboptimal.}
\looseness=-1
In both architectures, exactly one dataset (exchange\_rate) has its
best point estimate at the finest output grid (Table~\ref{tab:p18});
on the other seven the best tested grid is
$V_{\mathrm{out}}\in\{256,1024\}$ and the finest grid shows
$1.3$--$67.6\%$ excess CRPS, a descriptive quantity without an
interval.  Fixed output-only contrasts---$(256,256)$ and $(256,1024)$
against $(256,4096)$, no reselection---significantly favor a coarser
output on six of eight datasets for the encoder--decoder (six after
adjustment) and on two of eight for the decoder-only model (one after
adjustment); the remaining datasets are not separated from zero, and
exchange\_rate reverses significantly in both architectures.  On four
encoder--decoder datasets the coarsest tested grid is best, so the
optimum there is not bracketed and may lie at or below 256.  A finite
best output vocabulary is what Theorem~\ref{thm:TO1} derives under
per-cell prior mass, but this experiment does not identify that
mechanism in trained heads.

\paragraph{Input refinement: measured cost.}
\looseness=-1
Holding $V_{\mathrm{out}}=1024$, the fixed contrast $(4096,1024)$
against $(256,1024)$ measures the cost of refining the input
(Table~\ref{tab:p18}, right).  For the encoder--decoder the fine input
is significantly worse on four of eight datasets, by $0.5$--$3.3\%$
(point estimates; interval upper ends reach $13.7\%$), not separated
from zero on three, and significantly better on exchange\_rate
($-4.2\%$).  For the decoder-only model the point estimates favor the
coarse input on seven datasets ($+1.4\%$ to $+21.4\%$), significantly
on two (ETTh1, traffic); exchange\_rate again reverses ($-41.4\%$).
Outside exchange\_rate a coarse input is thus never significantly
worse, with architecture-dependent strength.  Exchange\_rate reverses
in every vocabulary comparison below; its near-random-walk
behavior---a conditional law tracking the last observed level with
little spread---is a plausible reading that we do not test, and we do
not attribute the reversal to tails.

\subsection{Supervision Density: Ledger and Intervention}
\label{sec:exp-masking}

\looseness=-1
In a sequence model every input-token occurrence updates one
input-embedding row ($n_{\mathrm{ctx}}{=}4{,}915{,}200$ here), while
only supervised labels update the output head
($n_{\mathrm{lab}}{=}38{,}400$, one per window).  We audit occupancy
on the marginal token bins from which these rows are estimated---per-cell accounting at the parameter
level, not the full-context $\PsiOcc$: nearly every 128-token context
occurs once, so the $128\times$ ratio counts tokens, not effective
samples.  The occupancy ratio $\Khalf/B\approx0.13$ is the same on both sides,
so the output envelope exceeds the input one by
$\sqrt{128}\approx11.3$ \emph{by construction}; this motivates
manipulating supervision directly.

\looseness=-1
Hypothesis~(iii) makes the output-side penalty respond to supervision.
We hold architecture, data, and vocabulary fixed
($V_{\mathrm{in}}{=}256$) and change \emph{only} the decoder-only
model's loss mask:
the sparse arm supervises the final position of each window (one
label), the dense arm every position (${\approx}127$ labels per
window).  Matched across arms at each output vocabulary: parameter
count, sampled windows, optimizer (AdamW, constant learning rate,
1{,}200 updates, batch 32), loss normalization (mean over valid
targets), and evaluation.  Not excluded: dense targets have shorter
histories and are correlated, gradients reach new positions, and
capacity may interact with supervision.
Let $S=\log\mathrm{CRPS}(4096)-\log\mathrm{CRPS}(256)$
measure the fine-output penalty; both arms use the same $256$ and
$4096$ output architectures, so the change in $S$ cancels
supervision-independent head-size effects, though not
head-size-by-supervision interactions.  The hypothesis is that dense
supervision reduces $S$; the sparse arm reproduces the factorial
cells to $0.5\%$ (median).

\begin{table}[t]
\centering
\caption{Dense-supervision intervention: penalty change $\Delta S$
(channel-paired median of $S_{\mathrm{dense}}-S_{\mathrm{sparse}}$)
when every position is supervised instead of the last
(${\approx}127$ labels per window).  Negative =
penalty shrinks as hypothesized; shrink $=100(1-e^{\Delta S})$; bold:
$95\%$ CI excludes zero (unadjusted).}
\label{tab:masking}
\footnotesize
\begin{tabular}{lrrr}
\toprule
Dataset & $\Delta S$ & $95\%$ CI & shrink \\
\midrule
traffic & $\mathbf{-0.131}$ & $[-0.171,-0.080]$ & $12.3\%$ \\
ETTm2 & $\mathbf{-0.089}$ & $[-0.175,-0.028]$ & $8.5\%$ \\
ETTh2 & $-0.042$ & $[-0.118,+0.012]$ & $4.1\%$ \\
exchange\_rate & $\mathbf{-0.031}$ & $[-0.062,-0.011]$ & $3.1\%$ \\
weather & $-0.031$ & $[-0.161,+0.014]$ & $3.0\%$ \\
electricity & $-0.028$ & $[-0.044,+0.002]$ & $2.8\%$ \\
ETTh1 & $+0.005$ & $[-0.017,+0.027]$ & $-0.5\%$ \\
ETTm1 & $\mathbf{+0.027}$ & $[+0.008,+0.039]$ & $-2.7\%$ \\
\bottomrule
\end{tabular}
\end{table}

\looseness=-1
Table~\ref{tab:masking} reports all eight datasets: the penalty
decreases on six by point estimate, nominally significantly on three
(traffic $-12.3\%$, ETTm2 $-8.5\%$, exchange\_rate $-3.1\%$), and
increases significantly on ETTm1 ($+2.7\%$).  Within the
intervention's own arms, the best tested output vocabulary (point
estimate) moves \emph{upward} on three datasets (ETTh2, ETTm2,
weather; $1024\to4096$) and downward on none; three grid sizes show
direction only and cannot test the $\sqrt m$ form.  Supervision
density therefore changes the output-side cost, but label count is
not established as the cause: the confounds above remain, and a
related control that enlarges the training pool $16\times$ (fixed
update count, tied vocabularies) shows no significant shift in the
hypothesized direction on any of eight datasets, with ETTh2
significantly reversed.

\subsection{Replication and Longer Horizons}\label{sec:exp-replication}

\looseness=-1
We train the
same scratch recipe on seven datasets beyond ETTh1, the dataset of
an earlier pilot, and
compare shared vocabularies $V{=}1024$ and $V{=}4096$, reported as
the CRPS change of $1024$ relative to $4096$ (negative = coarse
better): four datasets differ significantly (ETTm1 $-7.3\%$, electricity $-5.8\%$, traffic
$-20.5\%$, weather $-1.5\%$), two show no significant difference (ETTh2 $-0.5\%$,
ETTm2 $+1.5\%$), and exchange\_rate reverses ($+7.7\%$).  With the
pilot's ETTh1 result ($-9.4\%$, CI $[-11.5\%,-6.5\%]$), the preference is nominally
significant on five of eight datasets (unadjusted); exchange\_rate
again reverses.

\looseness=-1
To rule out a one-step-scoring artifact, we re-evaluated the same 70
trained models under a standard long-horizon
protocol~\citep{wu2021autoformer,zeng2023transformers}: lookback 96,
autoregressive rollout, horizons 96--336.
The four significant one-step preferences stay significant at every
horizon and exchange\_rate stays reversed; ETTm2's point estimate
changes sign ($+1.5\%$ at one step, $-0.4\%$ at horizon 336) and is
non-significant throughout.  The effect \emph{grows} with
the horizon for the two largest datasets (traffic
$-20.5\%\to-28.9\%$, electricity $-5.8\%\to-26.3\%$).  Deterministic
point metrics (MAE/MSE) agree on electricity and traffic only; on the
other datasets their changes are within $3\%$ and of mixed sign.

\subsection{Input Tolerance in Nine Pretrained Forecasters}
\label{sec:exp-pretrained}

\begin{figure}[t]
\centering
\includegraphics[width=0.78\columnwidth]{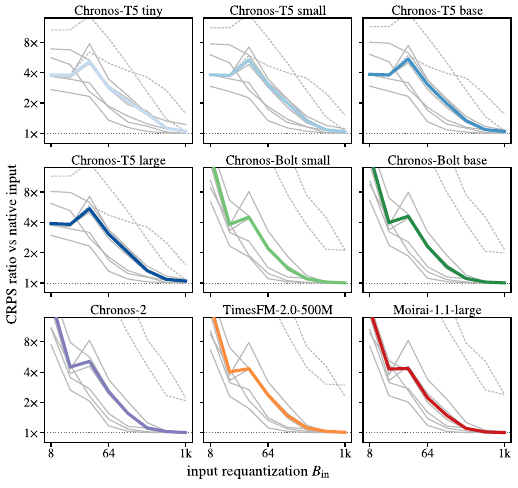}
\caption{Nine pretrained forecasters under input discretization: CRPS
ratio versus native input (gray: datasets; color: median; dashed:
exchange\_rate and weather, whose native error is already low---no
plateau).}
\label{fig:tol9}
\end{figure}

\looseness=-1
The scratch experiments have a scale ceiling, so we probe the
input-side hypothesis on nine frozen pretrained
forecasters---four Chronos-T5 and two Chronos-Bolt
sizes~\citep{ansari2024chronos}, Chronos-2~\citep{ansari2025chronos2},
TimesFM-2.0-500M~\citep{das2024timesfm}, and
Moirai-1.1-large~\citep{woo2024moirai}---by discretizing their inputs to
$B_{\mathrm{in}}\in\{8,\dots,1024\}$ (octave-spaced) on the same eight
datasets.  All
nine trace the same plateau-then-cliff median response
(Figure~\ref{fig:tol9}): 8
input bins degrade
severely ($+173\%$ to $+33{,}845\%$ CRPS across models and datasets);
at 256 the residual cost is model-dependent (Chronos-T5-tiny:
channel-median $+7.0\%$ even on its most tolerant dataset; larger
models: as little as $+0.4\%$); and the response flattens between 512 and 1024.
The Chronos-T5 default of 4096 sits deep inside the flat region, and
the natively continuous patch-based models tolerate post-hoc
discretization to the same $512$--$1024$ bins.

\subsection{When Vocabulary Choice Matters}\label{sec:exp-scope}

\looseness=-1
First, replacing a
\emph{pretrained} Chronos checkpoint's $4096$-token vocabulary by the
theory-selected $256$ (backbone retained, embeddings and head resized, then fine-tuned)
leaves CRPS statistically unchanged (median relative change $+0.011$,
CI
$[-0.085,+0.072]$), and on a fixed-version GIFT-Eval protocol
\citep[97 configurations;][]{aksu2024gifteval} every
re-tokenized variant underperforms the original checkpoint: the
vocabulary effect is set at training time and is at best neutral once
a pretrained backbone is retained.
Second, in a proportional-odds control~\citep{mccullagh1980ordinal}
whose model class contains the truth, a saturated softmax's error is
flat in the output vocabulary at the original scale and mildly
\emph{decreasing} at $16\times$ the sample size (log--log slope $-0.019$, CI
$[-0.028,-0.010]$): in class, where this maximum-likelihood fit
applies no per-cell smoothing, output refinement is free or mildly
beneficial---consistent with the absence of Theorem~\ref{thm:TO1}'s
penalty, not a test of it.

\section{Conclusion}\label{sec:conclusion}

\looseness=-1
Time-series tokenization is a joint distortion and estimation problem
whose finite-sample price is set by the occupancy of input
contexts, not by nominal vocabulary size.  The dual-grid theorem
separates output distortion, input coarsening, and occupancy at sharp
rates; occupancy-based selection recovers the oracle where nominal
counting fails.  For count-table estimators the two grids
follow different scaling forms---occupancy on the input side,
per-cell prior mass on the output side---with constants that need
calibration.  For trained forecasters this two-sided form is a
hypothesis, and the evidence is directional: outside one dataset a
coarse input is never significantly worse, the finest output grid is
best on one of eight, and dense supervision lowers the fine-output
penalty on six of eight by point estimate (three nominally
significant, one significantly reversed).  The coarse-vocabulary
preference is nominally significant on five of eight datasets in
replication, grows with horizon on the two largest, appears as input
tolerance in nine pretrained forecasters, and does not transfer to
pretrained backbones: vocabulary is a training-time design decision.

\paragraph{Limitations.}
The main theorem is one-step and i.i.d.; the thinning ratio that
would turn token counts into effective samples is not quantified.
The add-$\alpha$ theorem is estimator-level: fixed per-cell prior
mass is not identified in trained heads, and label count is not
established as the cause of the supervision effect.  Three vocabulary
sizes test direction, not the square-root form, and four
encoder--decoder optima sit at the 256 grid edge.  Which regime of
Proposition~\ref{prop:lower-lipschitz} applies is not estimated, and
Corollary~\ref{cor:C1} does not cover polynomially growing radii.
Naive and continuous-output baselines are absent, and only our scratch
models expose an independent output vocabulary, capping that side's
scale.
\section*{Acknowledgments}
This work was supported by the National Natural Science Foundation of China (Grant No. 62677046).

\bibliography{references}

\ifinlineappendix
\appendix

\section{Complete Proofs}\label{app:proofs}

\subsection{Formal statements deferred from the main text}
\label{app:deferred}

The main text states the setup and the design laws in compact form.  This
subsection collects the displayed definitions, the exact statements, and the
scope propositions that were deferred for space.  Nothing here is new
relative to the main text; it is the formal version of what
Sections~\ref{sec:setup} and~\ref{sec:laws} state in prose.

\paragraph{Setup.}
The coordinatewise Wasserstein-Lipschitz condition on the conditional law is
\begin{equation}\label{eq:lag-lipschitz}
  \Wone(P_h,P_{h'})
  \le \sum_{i=1}^k \lambda_i |h_i-h_i'|,
\end{equation}
with $\Lamtot=\sum_i\lambda_i$.  The natural-coupling distortions of the two
grids are
\begin{equation}\label{eq:dual-distortions}
 \begin{aligned}
 D_{\mathrm{in},i}
   &=\Ebb|H_i-d_{\mathrm{in},i}(q_{\mathrm{in},i}(H_i))|,\\
 \Dout&=\Ebb|Y-d_{\mathrm{out}}(q_{\mathrm{out}}(Y))|.
 \end{aligned}
\end{equation}
For a quantizer--dequantizer pair we write $Q=d_{\#}q_{\#}$ for the
induced reconstruction channel acting on laws; $Q_{\mathrm{out}}$
denotes the output channel and $Q_\Tok$ that of a generic tokenizer
$\Tok$.  Inside context $z$, with $\bar P_z=\Ebb[P_H\mid Z=z]$ and
$p_z=q_{\mathrm{out}\#}\bar P_z$, and with $N_z$, $N_{zj}$ the context and
context--output counts, the fixed estimator is
\begin{equation}\label{eq:smoothed-table}
 \widehat p_{zj}=\frac{N_{zj}+1/V_{\mathrm{out}}}{N_z+1},
\end{equation}
so the prior has total mass one; this is not coordinatewise add-one
smoothing.  The forecast is $\widehat P_Z=d_{\mathrm{out}\#}\widehat p_Z$ and
the risk is
\begin{equation}\label{eq:risk}
 \Risk_n=\Ebb\Wone(P_H,\widehat P_Z).
\end{equation}
The $\Wone$ risk dominates the excess CRPS~(Gneiting and Raftery 2007): for
any forecast $Q$ and target law $P$ on the line,
$\Ebb_{Y\sim P}\{\operatorname{CRPS}(Q,Y)-\operatorname{CRPS}(P,Y)\}
 =\int(F_Q-F_P)^2\le\int|F_Q-F_P|=\Wone(Q,P)$, since $|F_Q-F_P|\le1$.
Bounds on~\eqref{eq:risk} therefore transfer to the proper score used in our
real-data protocol.

\paragraph{Exact form of the estimation lemma and the tied-grid bound.}
Lemma~\ref{lem:L4} states that for the estimator~\eqref{eq:smoothed-table},
output support in $[-R_{\mathrm{out}},R_{\mathrm{out}}]$, and i.i.d. pairs,
\begin{equation}\label{eq:L4}
 \Ebb\sum_z\pi_z
 \Wone(d_{\mathrm{out}\#}\widehat p_z,
       d_{\mathrm{out}\#}p_z)
 \le 4R_{\mathrm{out}}\PsiOcc(\pi).
\end{equation}
The constant four is explicit and uniform in the output vocabulary.  For a
stationary tied uniform grid, Theorem~\ref{thm:T1} specializes to
\begin{equation}\label{eq:T1-tied}
 \Risk_n
 \le (1+2\Lamtot)\{R/B+T(R)\}+4R\PsiOcc(\pi).
\end{equation}

\begin{corollary}[Insufficient memory]\label{cor:memory}
If the predictor sees only the last $L<k$ values, add
\[
 M(L)=\Ebb\Wone\{\Lcal(Y\mid X_{\le t}),
                   \Lcal(Y\mid X_{t-L+1:t})\}
\]
to the right side of~\eqref{eq:T1}, provided the $L$-suffix conditional
family itself satisfies~\eqref{eq:lag-lipschitz} on its own $L$ lags, so
that~\eqref{eq:T1} applies to that family with $\Lamtot$ replaced by the
corresponding $\sum_{i\le L}\lambda_i$.  (The suffix family is a
different family from the full-history one and does not inherit the
coordinatewise constants automatically.)  Under fading-memory weights and
$\Ebb|X|=\mu$, $M(L)\le2\mu\sum_{i>L}\lambda_i$.  If the conditional family
also obeys a uniform $T_1$ transport inequality with constant $\sigma_T^2$,
then $M(L)\le\sqrt{2\sigma_T^2G(L)}$, where $G(L)$ is the predictive
information gap.
\end{corollary}

The corollary bounds the error of truncating memory; it does not
provide a method for choosing the context length.

On a support of diameter $2R$ the $T_1$ assumption is automatic: Pinsker's
inequality gives
$\Wone\le2R\,\mathrm{TV}\le2R\sqrt{\mathrm{KL}/2}=\sqrt{2R^2\,\mathrm{KL}}$,
so every conditional law---including the suffix-conditioned references in
$M(L)$---satisfies $T_1$ with $\sigma_T^2=R^2$; after truncation no extra
hypothesis is needed.

\begin{proposition}[Dependent trajectories via thinning]\label{prop:thinning}
Suppose the scalar process is $\beta$-mixing.  Select context--target pairs
whose starting indices are $q$ apart, where $q>k+1$, and let
$m=\lfloor n/q\rfloor$.  The resulting estimator satisfies
\begin{equation}\label{eq:thinning}
 \begin{aligned}
 \Ebb\Risk(\widehat P_{\mathrm{thin}})
 &\le \Dout+2\sum_i\lambda_iD_{\mathrm{in},i}\\
 &\quad+4R\Psi_m(\pi)+2R(m-1)\beta_X(q-k-1).
 \end{aligned}
\end{equation}
This statement concerns the thinned estimator only; it does not assert that a
full-sample dependent estimator obeys the i.i.d. $\Psi_n$ bound.
\end{proposition}

\begin{proposition}[Cross-fitted occupancy]\label{prop:crossfit}
Fix the tokenizer, and hence the context map $h\mapsto z$, before splitting.
Partition $n$ i.i.d. contexts into $K$ equal folds $I_r$.  With fold and
complement counts $N_z^{(r)}$ and $N_z^{(-r)}$, define
\begin{equation}\label{eq:crossfit}
 \widehat\Psi_K=\frac1K\sum_{r=1}^K\sum_z
 \frac{N_z^{(r)}}{|I_r|}(N_z^{(-r)}+1)^{-1/2}.
\end{equation}
Then $\Ebb\widehat\Psi_K=\Psi_{n(1-1/K)}(\pi)\ge\Psi_n(\pi)$.  The default
$K=5$ therefore estimates the conservative $0.8n$-sample occupancy
complexity.  Two caveats delimit the guarantee.  For dependent folds the
exact unbiasedness need not hold; a descriptive audit on 107 real series
finds blocked folds shift $\widehat\Psi_K$ upward by a median
$1.3$--$8.8\%$ relative to random folds without changing any vocabulary
selection (Section~\ref{app:bexp}).  For data-driven tokenizers (e.g.\
quantile bins fit on the same sample) the fixed-map premise fails; we then
use nested cross-fitting~(Chernozhukov et al. 2018): (i) for each
fold $r$, fit the tokenizer on the
complement $I_{-r}$ only; (ii) encode both the complement and the held-out
fold with this same map; (iii) form $N_z^{(-r)}$, $N_z^{(r)}$, and the
summand of \eqref{eq:crossfit} under that map; (iv) after the vocabulary is
selected, refit the tokenizer once on the full sample.  The resulting
$\widehat\Psi_K$ is treated as a protocol-level statistic rather than an
unbiased estimate.  The final full-sample refit is a data-dependent map, so
the fixed-tokenizer premise of Theorem~\ref{thm:T1} does not cover it
verbatim; we adopt the refit as standard practice and treat its risk as
outside the stated guarantees.
\end{proposition}

\paragraph{Design laws.}
The profile balanced in Corollary~\ref{cor:C1} is
\begin{equation}\label{eq:occupancy-profile}
 g_n(B)=D(B)+4R\sqrt{\frac{\Khalf(B)}{n+1}}.
\end{equation}

\begin{corollary}[Bounded-density occupancy]\label{cor:bounded-density}
Suppose the context vector $H\in\Rbb^k$ has a density $f_k$ with
$0<c\le f_k\le C<\infty$ on a compact support $\mathcal K$ with regular
boundary (e.g.\ a finite union of Lipschitz domains), and the input
tokenizer is a \emph{quasi-uniform} product grid: each coordinate is cut
into $\Theta(B)$ intervals of length $\Theta(1/B)$.  (A diameter
condition alone would not suffice, since it permits slivers whose volume
is of smaller order than $B^{-k}$ and whose number then exceeds
$B^{k}$.)  Then
$\Khalf(B)\asymp B^{k}$, so $d=k$ and, with $s=1$,
Corollary~\ref{cor:C1} gives $\Bstar\asymp n^{1/(k+2)}$.
\end{corollary}

\begin{proof}
There are $\asymp B^k$ interior cells, each of volume $\asymp B^{-k}$ and
hence mass $\pi_z\asymp B^{-k}$, so
$\sum_z\sqrt{\pi_z}\gtrsim B^k\cdot B^{-k/2}=B^{k/2}$.  Conversely,
Cauchy--Schwarz gives $(\sum_z\sqrt{\pi_z})^2\le M_{\mathrm{occ}}$, the
number of occupied cells, which is $O(B^k)$ for compact support.  The
$O(B^{k-1})$ boundary cells contribute at most
$O(B^{k-1})\sqrt{CB^{-k}}=O(B^{k/2-1})$ to $\sum_z\sqrt{\pi_z}$, a lower
order.
\end{proof}

The two lower bounds of Propositions~\ref{prop:lower-discrete}
and~\ref{prop:lower-lipschitz} read, in display form,
\begin{equation}\label{eq:lower-discrete}
 \inf_{\widehat P}\sup_P
 \Ebb\Wone(\widehat P_Z,P_Z)
 \ge \frac{R}{12}\min\left\{1,\sqrt{\frac{M}{n}}\right\}
\end{equation}
and
\begin{equation}\label{eq:lower-lipschitz}
\begin{aligned}
 &\inf_{\widehat P}\sup_{P\in\mathcal P(L,R)}
 \Ebb\int\Wone(\widehat P_x,P_x)dP_X(x)\\
 &\qquad\gtrsim \max\Bigl\{Rn^{-\frac12},\;
   L^{\frac{k}{k+2}}R^{\frac{2}{k+2}}n^{-\frac{1}{k+2}}\Bigr\}.
\end{aligned}
\end{equation}
The truncation rule of Corollary~\ref{cor:C2} is
\begin{equation}\label{eq:Rstar}
 \Pbb(|X|>\Rstar)=\frac1B,
\end{equation}
and the companding statement of Theorem~\ref{thm:T3} is
\begin{equation}\label{eq:Dq_lambda}
 \Dq(\lambda)
 =\frac1{4B}\int\frac{f(x)}{\lambda(x)}dx+o(B^{-1}),
\end{equation}
uniquely minimized by
\begin{equation}\label{eq:T3}
 \lambda^*(x)=
  \frac{\sqrt{f(x)}}{\int\sqrt{f(u)}du},\qquad
  \Dq^*=\frac{(\int\sqrt f)^2}{4B}+o(B^{-1}).
\end{equation}
Our pipeline applies companding after truncation to $[-R,R]$ with a kernel
plug-in density that is strictly positive, so the compact-support statement
is the operative one.  For densities that vanish somewhere or have unbounded
support (with $\int\sqrt{f}<\infty$) the same first-order formula and
optimizer are classical
(Zador 1982; Graf and Luschgy 2000), via a substantially harder
argument; Corollary~\ref{cor:C5} invokes that general form.  Theorem~\ref{thm:T3}
concerns reconstruction $\Dq=\Ebb|X-\widehat X|$: the natural coupling implies
$\Wone(P,Q_\Tok P)\le\Dq$, but it does not say that $\sqrt f$ minimizes
finite-sample predictive CRPS.  For $k>1$, per-coordinate equal-mass bins need
not make the joint occupancy uniform, so the maximality of $\Khalf$ at the
uniform law is exact only in the fixed-support sense.  The channels consistent
with the bound that could still explain an equal-mass advantage are the
distortion terms, the conditional-CDF geometry that $\Wone$ and CRPS
integrate, and the gap between the realized $\Psi_n(\pi)$ and its $\Khalf$
envelope.

\subsection{Quantization and history coarsening}

The two distortion channels of Theorem~\ref{thm:T1} are stated in the
main text in prose; their formal statements are the following.

\begin{lemma}[Output quantization]\label{lem:L12}
Interior cells reconstructed at their midpoints incur
$\Ebb\Wone(P_H,Q_{\mathrm{out}}P_H)\le\bar\Delta/2+T(R)$.
\end{lemma}

\begin{proof}[Proof of Lemma~\ref{lem:L12}]
Let $\widehat Y=d_{\mathrm{out}}(q_{\mathrm{out}}(Y))$ and use the natural
coupling $(Y,\widehat Y)$.  If $|Y|\le R$, midpoint reconstruction gives
$|Y-\widehat Y|\le\bar\Delta/2$; with arbitrary in-cell reconstruction
points the same coupling bounds $|Y-\widehat Y|$ by the maximal distance
from an interior point to its cell's reconstruction value.  If $|Y|>R$,
the corresponding overflow
token is reconstructed at $\operatorname{sign}(Y)R$, giving
$|Y-\widehat Y|=(|Y|-R)_+$.  Therefore
\[
 \begin{aligned}
 \Wone(P_H,Q_{\mathrm{out}}P_H)
 &\le \Ebb[|Y-\widehat Y|\mid H]\\
 &\le \bar\Delta/2+\Ebb[(|Y|-R)_+\mid H].
 \end{aligned}
\]
Taking expectation over $H$ proves the claim.  For $B$ uniform cells,
$\bar\Delta=2R/B$.
\end{proof}

\begin{lemma}[History coarsening]\label{lem:L3}
$\Ebb\Wone(P_H,\bar P_Z)\le2\sum_{i=1}^k\lambda_iD_{\mathrm{in},i}$, where
$\bar P_Z=\Ebb[P_H\mid Z]$.
\end{lemma}

\begin{proof}[Proof of Lemma~\ref{lem:L3}]
Fix $h$ with input token context $z$.  If $H'$ is an independent draw from
$\Lcal(H\mid Z=z)$, convexity of $\Wone$ under mixtures gives
\[
 \begin{aligned}
 \Wone(P_h,\bar P_z)
 &\le \Ebb[\Wone(P_h,P_{H'})\mid Z=z,H=h]\\
 &\le \sum_i\lambda_i\Ebb[|h_i-H_i'|\mid Z=z,H=h].
 \end{aligned}
\]
Insert $d_{\mathrm{in},i}(z_i)$ between $h_i$ and $H_i'$, then average over
$H\mid Z=z$.  The two resulting terms have the same conditional law, hence
\[
 \Ebb[|H_i-H_i'|\mid Z=z]
 \le2\Ebb[|H_i-d_{\mathrm{in},i}(Z_i)|\mid Z=z].
\]
Multiplying by $\Pbb(Z=z)$ and summing over $z$ yields
$2\sum_i\lambda_iD_{\mathrm{in},i}$.  This argument includes overflow cells:
their unbounded raw displacement is contained in the expectation defining
$D_{\mathrm{in},i}$.
\end{proof}

\subsection{Native Wasserstein estimation and the main bound}

\begin{proof}[Proof of Lemma~\ref{lem:L4}]
Fix $z$ and condition on $N_z=m$.  Order the output reconstruction points as
$x_1<\cdots<x_V$ in $[-R,R]$.  For $m\ge1$, the empirical distribution
$p_{\mathrm{emp}}$ satisfies the one-dimensional identity
\[
 \Wone(p_{\mathrm{emp}},p_z)
 =\sum_{j=1}^{V-1}(x_{j+1}-x_j)
       |F_{\mathrm{emp},j}-F_{z,j}|.
\]
Since $mF_{\mathrm{emp},j}\sim\operatorname{Binomial}(m,F_{z,j})$,
\[
 \Ebb|F_{\mathrm{emp},j}-F_{z,j}|
 \le\sqrt{F_{z,j}(1-F_{z,j})/m}
 \le\frac1{2\sqrt m}.
\]
The spacings telescope to at most $2R$, and thus
\begin{equation}\label{eq:app-empirical-cdf}
 \Ebb[\Wone(p_{\mathrm{emp}},p_z)\mid m]\le R/\sqrt m.
\end{equation}

Let $u$ be uniform over all $V=B_{\mathrm{out}}+2$ output tokens.  The fixed
smoothing rule is
$\widehat p=(mp_{\mathrm{emp}}+u)/(m+1)$.  Convexity under mixtures and the
diameter bound imply
\begin{equation}\label{eq:app-smoothing}
 \Wone(\widehat p,p_{\mathrm{emp}})
 \le\frac1{m+1}\Wone(u,p_{\mathrm{emp}})
 \le\frac{2R}{m+1}.
\end{equation}
For $m\ge1$, equations~\eqref{eq:app-empirical-cdf}--\eqref{eq:app-smoothing}
and $m+1\le2m$ give
\[
\begin{aligned}
 \Ebb[\Wone(\widehat p,p_z)\mid m]
 &\le \frac{R}{\sqrt m}+\frac{2R}{m+1}\\
 &\le\frac{2\sqrt2R}{\sqrt{m+1}}
 \le\frac{4R}{\sqrt{m+1}}.
\end{aligned}
\]
For $m=0$, $\widehat p=u$ and the support-diameter bound gives
$\Wone(u,p_z)\le2R\le4R$.  Averaging the unified inequality over
$N_z\sim\operatorname{Binomial}(n,\pi_z)$, weighting by $\pi_z$, and summing
over $z$ proves~\eqref{eq:L4}.  The two overflow tokens are already among the
ordered support points, so no additional term is hidden in the constant.
\end{proof}

\begin{proof}[Proof of Theorem~\ref{thm:T1}]
For each test pair, use
\begin{align*}
 \Wone(P_H,d_{\mathrm{out}\#}\widehat p_Z)
 &\le \Wone(P_H,\bar P_Z)
 +\Wone(\bar P_Z,Q_{\mathrm{out}}\bar P_Z)\\
 &\quad+\Wone(Q_{\mathrm{out}}\bar P_Z,
                 d_{\mathrm{out}\#}\widehat p_Z).
\end{align*}
Lemma~\ref{lem:L3} bounds the first expectation by
$2\sum_i\lambda_iD_{\mathrm{in},i}$.  The natural output coupling makes the
second expectation exactly bounded by $D_{\mathrm{out}}$.  Conditional output
tokenization commutes with dequantization, so Lemma~\ref{lem:L4} bounds the
third term by $4R_{\mathrm{out}}\Psi_n(\pi)$.  This proves~\eqref{eq:T1}.
For a shared stationary grid, all input distortions agree and the first term
becomes $2\Lamtot D_{\mathrm{in}}$.  Lemma~\ref{lem:L12} bounds both input and
output distortions by $R/B+T(R)$, proving~\eqref{eq:T1-tied}.
\end{proof}

\begin{proof}[Proof of Corollary~\ref{cor:Khalf}]
For $N\sim\operatorname{Binomial}(n,p)$ and $p>0$, expand the binomial sum or
use $1/(r+1)=\int_0^1t^r\,dt$ to obtain
\[
 \Ebb\frac1{N+1}
 =\frac{1-(1-p)^{n+1}}{(n+1)p}
 \le\min\left\{1,\frac1{(n+1)p}\right\}.
\]
Because the square root is concave,
\[
\begin{aligned}
 \Ebb(N+1)^{-1/2}
 &\le\sqrt{\Ebb(N+1)^{-1}}\\
 &\le\min\{1,((n+1)p)^{-1/2}\}.
\end{aligned}
\]
Multiplying by $p=\pi_z$ and summing bounds $\PsiOcc(\pi)$ by
$\sum_z\pi_z\min\{1,((n+1)\pi_z)^{-1/2}\}$.  This sum is at most one by
its first branch and at most
$(n+1)^{-1/2}\sum_z\sqrt{\pi_z}
=\sqrt{\Khalf/(n+1)}$ by its second branch; taking the smaller bound
proves~\eqref{eq:Khalf}.  Contexts with $p=0$ contribute zero by continuity.
\end{proof}

\begin{proof}[Proof of Corollary~\ref{cor:memory}]
Insert the conditional law based on the last $L$ observations between the
full-history law and the forecast and apply the triangle inequality.  This
adds exactly $M(L)$ and leaves the risk of forecasting the
suffix-conditioned family, which is where the stated hypothesis is
used: \eqref{eq:T1} is applied to that family, not to the full-history
one.  Couple two remote histories conditionally on their common
visible suffix.  Lags $i\le L$ agree, while for $i>L$ stationarity and the
triangle inequality give $\Ebb|X_i-X_i'|\le2\Ebb|X|=2\mu$.
Equation~\eqref{eq:lag-lipschitz} then yields
$M(L)\le2\mu\sum_{i>L}\lambda_i$.

For the information statement, write
\[
 G(L)=\Ebb\operatorname{KL}
 \{\Lcal(Y\mid X_{\le t})\Vert
   \Lcal(Y\mid X_{t-L+1:t})\}.
\]
Apply the assumed $T_1$ inequality pointwise and Jensen's inequality to obtain
$M(L)\le\sqrt{2\sigma_T^2G(L)}$.  Without this transport assumption, the KL
identity alone does not upper-bound $\Wone$.
\end{proof}

\subsection{Adaptive constant, per-cell priors, and the two-sided law}
\label{app:twosided-proofs}

Throughout this subsection $t_1<\cdots<t_V$ denote the ordered
dequantization points of the output grid, with support contained in
$[-R_{\mathrm{out}},R_{\mathrm{out}}]$ and diameter
$t_V-t_1\le2R_{\mathrm{out}}$.  The adaptive refinement of the
estimation constant quoted after Theorem~\ref{thm:T1} is the following.

\begin{proposition}[Adaptive estimation constant]\label{prop:TJ}
For a law $p$ on ordered dequantization points $t_1<\cdots<t_V$ with CDF
$F$, set $J(p)=\sum_{j<V}(t_{j+1}-t_j)\sqrt{F_j(1-F_j)}\le
R_{\mathrm{out}}$.  Under the assumptions of Theorem~\ref{thm:T1},
\begin{equation}\label{eq:TJ}
 \begin{aligned}
 &\Ebb\sum_z\pi_z\Wone(d_{\mathrm{out}\#}\widehat p_z,d_{\mathrm{out}\#}p_z)\\
 &\qquad\le\sqrt2\,\Psi_J(\pi)+2R_{\mathrm{out}}\PsiOcc(\pi),
 \end{aligned}
\end{equation}
where $\Psi_J(\pi)=\sum_z\pi_z\,J(p_z)\,\Ebb(N_z+1)^{-1/2}$.
\end{proposition}

\begin{proof}[Proof of Proposition~\ref{prop:TJ}]
Fix a context $z$ and condition on $N_z=m$.  For $m\ge1$ let
$\widehat p^{\mathrm{emp}}_z$ be the empirical table.  The ordered-grid
identity gives
$\Wone(d_{\mathrm{out}\#}\widehat p^{\mathrm{emp}}_z,
       d_{\mathrm{out}\#}p_z)
 =\sum_{j<V}(t_{j+1}-t_j)\,|\widehat F_j-F_j|$,
where $m\widehat F_j\sim\operatorname{Binomial}(m,F_j)$, so
$\Ebb|\widehat F_j-F_j|\le\sqrt{F_j(1-F_j)/m}$ and summation yields
$\Ebb\,\Wone(\widehat p^{\mathrm{emp}}_z,p_z)\le J(p_z)/\sqrt m$.  The
smoothed table is the mixture
$\widehat p_z=(m\,\widehat p^{\mathrm{emp}}_z+u)/(m+1)$ with $u$ uniform;
joint convexity of $\Wone$ and support diameter at most
$2R_{\mathrm{out}}$ give
$\Wone(\widehat p_z,\widehat p^{\mathrm{emp}}_z)\le
 2R_{\mathrm{out}}/(m+1)$.
Since $1/\sqrt m\le\sqrt2/\sqrt{m+1}$ and $1/(m+1)\le1/\sqrt{m+1}$,
for $m\ge1$
\[
\begin{aligned}
 &\Ebb[\Wone(d_{\mathrm{out}\#}\widehat p_z,d_{\mathrm{out}\#}p_z)
      \mid N_z=m]\\
 &\qquad\le\frac{\sqrt2\,J(p_z)+2R_{\mathrm{out}}}{\sqrt{m+1}},
\end{aligned}
\]
and for $m=0$ the estimator equals $u$ with
$\Wone(u,p_z)\le2R_{\mathrm{out}}$, so the display also covers $m=0$.
Taking expectations over $N_z$ and $z$ yields~\eqref{eq:TJ}, and
$J(p_z)\le\frac12(t_V-t_1)\le R_{\mathrm{out}}$ gives the
$(\sqrt2+2)R_{\mathrm{out}}\PsiOcc$ form, within the $4R_{\mathrm{out}}\PsiOcc$ of Lemma~\ref{lem:L4}.
\end{proof}

\begin{proof}[Proof of Theorem~\ref{thm:TO1}]
\emph{(a) Upper bound.}  The estimator is the mixture
\[
 \widehat p^{(\alpha)}
 =\frac{m}{m+\alpha V}\,\widehat p^{\mathrm{emp}}
 +\frac{\alpha V}{m+\alpha V}\,u ,
\]
so convexity of $\Wone$ gives
$\Wone(\widehat p^{(\alpha)},p)\le
 \frac{m}{m+\alpha V}\Wone(\widehat p^{\mathrm{emp}},p)
 +\frac{\alpha V}{m+\alpha V}\Wone(u,p)$.
The second term is at most $2R\,\alpha V/(m+\alpha V)$ by the diameter
bound.  For $m\ge1$ the first term has expectation at most
$J(p)/\sqrt m\le\sqrt2 J(p)/\sqrt{m+1}$ by the argument above; for $m=0$
it vanishes and the prior term alone equals the whole estimator.  This
is~\eqref{eq:TO1}.

\emph{(b) Lower bound.}  The cells are ordered but otherwise arbitrary,
so the witness is an extreme cell and the argument uses only the span of
the dequantized points.  Write $d_1\le\dots\le d_V$ for those points,
with $d_V-d_1=2R$.  Put $p=\delta_c$, so all $m$ labels land in cell $c$
and $\widehat p^{(\alpha)}_j=\alpha/(m+\alpha V)$ for every $j\ne c$.
Since $\Wone$ between a law and a point mass is the mean distance to that
point,
\[
 \Wone(d_{\#}\widehat p^{(\alpha)},d_{\#}p)
 =\frac{\alpha}{m+\alpha V}\sum_{j=1}^{V}\bigl|d_j-d_c\bigr|
\]
almost surely.  For every $j$, $|d_j-d_1|+|d_j-d_V|=d_V-d_1=2R$, hence
$\sum_j|d_j-d_1|+\sum_j|d_j-d_V|=2RV$ and at least one endpoint index
$c\in\{1,V\}$ satisfies $\sum_j|d_j-d_c|\ge RV$.  Choosing that extreme
cell gives
\[
 \Wone(d_{\#}\widehat p^{(\alpha)},d_{\#}p)
 \ \ge\ R\,\frac{\alpha V}{m+\alpha V}
\]
almost surely, for every $V\ge2$ and every ordered grid; this implies the
$(R/8)$ form quoted in the main text.  Constants are not optimized.

\emph{(c) Interior optimum.}  With $V\asymp B$ and $\alpha B\ll m$, the
output part of the risk is $g(B)=R/B+2R\alpha B/(m+\alpha B)\le
R/B+2R\alpha B/m$ up to lower-order terms; the first-order condition
$-R/B^2+2R\alpha/m=0$ gives $B^{*}=\sqrt{m/(2\alpha)}$, and $g$ is
convex in $\log B$, so the stationary point is the minimum.
\end{proof}

\begin{proposition}[Learned reconstruction points are cheap]
\label{prop:TO2}
Fit dequantization points $\widehat d_j$ as the within-cell empirical
mean of the $M_j\sim\operatorname{Binomial}(n_{\mathrm{lab}},
p^{\mathrm{mar}}_j)$ labels falling in cell $j$ (cell midpoint if
$M_j=0$), on a data fold independent of the conditional table.  If cell
$j$ has width $w_j\le\bar\Delta$, then for any forecast weights $q_j$,
\[
 \Ebb\sum_j q_j\,|\widehat d_j-d_j|
 \;\le\;\sqrt2\,\bar\Delta\sum_j q_j\,\Ebb(M_j+1)^{-1/2}.
\]
The displayed inequality holds for arbitrary weights; the order
statement that follows takes $q_j=p^{\mathrm{mar}}_j$, since it is that
choice which turns $\sum_j q_j(n_{\mathrm{lab}}p^{\mathrm{mar}}_j)^{-1/2}$
into $\sqrt{K^{\mathrm{out}}_{1/2}(B)/n_{\mathrm{lab}}}$; weights
concentrated on rare cells give a larger penalty.  For a uniform grid,
$\bar\Delta=2R/B$, so with those weights the codebook penalty is of
order $(R/B)\sqrt{K^{\mathrm{out}}_{1/2}(B)/n_{\mathrm{lab}}}$ and
\emph{decreases} in $B$: learned codebooks are not the mechanism behind
the interior output optimum.
\end{proposition}

\begin{proof}
Conditionally on $M_j=m\ge1$, the labels in cell $j$ are i.i.d. from a
law supported on an interval of width $w_j$, whose variance is at most
$w_j^2/4$; hence
$\Ebb[|\widehat d_j-d_j|\mid M_j=m]\le w_j/(2\sqrt m)
\le w_j\sqrt2/(2\sqrt{m+1})$.  For $M_j=0$ the midpoint is within
$w_j/2=w_j/(2\sqrt{0+1})$ of any point of the cell, in particular of the
conditional mean.  Independence of the fitting fold removes the
correlation between $\widehat d_j$ and the evaluation weights, and
taking expectations and summing completes the proof.
\end{proof}

\begin{proof}[Proof of Corollary~\ref{cor:twosided}]
The input claim is Corollary~\ref{cor:C1} with $s=1$ applied to the
context-token budget $n_{\mathrm{ctx}}$, whose occupancy dimension is
$d$.  The output claim is part~(c) of the proof of Theorem~\ref{thm:TO1} at
$m=n_{\mathrm{lab}}$, valid whenever $\alpha B^{*}\ll n_{\mathrm{lab}}$,
i.e., $\alpha\ll n_{\mathrm{lab}}$.  The two objectives share no
variable, so the optima decouple.
\end{proof}

\begin{proposition}[Per-lag allocation]\label{prop:CLAG}
Assume per-lag distortion $\sum_i a_i/B_i$ with $a_i\asymp\lambda_iR$
and a product-form envelope
$\Khalf(B_1,\ldots,B_k)\asymp\prod_iB_i^{d_i}$, with $a_i>0$ and
$d_i>0$ for every $i$, and treat the $B_i$ as continuous.  (A lag with
$d_i=0$ costs no occupancy and its stationarity condition pushes $B_i$
to the boundary; such lags are dropped from the system and refined
freely, and symmetrically for $a_i=0$.)  The minimizer of
$f(B)=\sum_i a_i/B_i+c\sqrt{\prod_iB_i^{d_i}/n}$ satisfies
$B_i\propto a_i/d_i\propto\lambda_i/d_i$, and at the optimum each lag's
coarsening term equals $d_i/2$ times the estimation term.
\end{proposition}

\begin{proof}
Write $g(B)=c\sqrt{\prod_iB_i^{d_i}/n}$.  Stationarity in $B_i$ reads
$-a_i/B_i^2+g\,d_i/(2B_i)=0$, i.e., $a_i/B_i=g\,d_i/2$, giving both
claims; each summand of $f$ is convex in $\log B$, so the stationary
point is the global minimum.  Recent or large-coefficient lags thus
receive finer grids.  We state this as a prediction: the experiments in
this paper do not test it.
\end{proof}

\subsection{Occupancy scaling and dependent data}

\begin{proof}[Expanded proof of Corollary~\ref{cor:C1}]
Under the stated regular variation assumptions, the distortion term has index
$-s$ and the estimation envelope has index $d/2$ in $B$, multiplied by
$n^{-1/2}$.  Their balance equation is
\[
 B^{-s}L_D(B)\asymp n^{-1/2}B^{d/2}L_K(B)^{1/2}.
\]
The inverse of a regularly varying function of positive index is regularly
varying with reciprocal index~(Bingham et al. 1987).  Hence any smallest rate-balancing sequence is
$n^{1/(d+2s)}$ times a slowly varying factor.  Both summands then have order
$n^{-s/(d+2s)}$ times a slowly varying factor.  Eventual monotonicity ensures
that moving by a fixed multiplicative factor away from this balance cannot
improve the leading order.  Note that $\Bstar$ is this balance point,
not an argmin: when $d=0$ the estimation envelope is flat in $B$ and
$g_n$ is non-increasing, so no finite minimizer exists, yet
$B\asymp n^{1/(2s)}$ still attains the optimal order $n^{-1/2}$; the
corollary should be read throughout as identifying the smallest
resolution attaining that order.  A limsup definition of $d_{\mathrm{ctx}}$ gives
only one-sided subsequential information, so the two-sided conclusion requires
the regular variation or power-envelope hypothesis stated in the corollary.
\end{proof}

\begin{proof}[Proof of Proposition~\ref{prop:thinning}]
A context--target pair spans $k+1$ consecutive scalar observations.  If pair
starts are $q$ apart, the number of unused scalar positions between adjacent
blocks is $q-k-1$, which is positive exactly when $q>k+1$.
Berbee's coupling (equivalently, the standard absolute-regularity blocking
lemma;~\citealp{yu1994rates}) couples the $m$ selected blocks to independent blocks with identical
marginals except on an event of probability at most
$(m-1)\beta_X(q-k-1)$.

On the successful coupling event, Theorem~\ref{thm:T1} applies with sample
size $m$.  On failure, compare the forecast trained on the actual blocks with
the forecast trained on their independent copies.  Both output forecasts are
supported in $[-R,R]$, so their Wasserstein distance is at most $2R$; the
triangle inequality shows that replacing one forecast by the other changes
the risk by at most $2R$.  Multiplying by the coupling-failure probability
gives the last term in~\eqref{eq:thinning}.  This proof makes no claim about
the unthinned full-sample estimator.  Under geometric mixing, choosing
$q\asymp k+\tau_{\mathrm{mix}}\log n$ makes the coupling remainder vanish and
gives $m=n/O(\log n)$.
\end{proof}

\begin{proof}[Proof of Proposition~\ref{prop:crossfit}]
Let $b=n/K$.  Under i.i.d. sampling, $N_z^{(r)}$ and $N_z^{(-r)}$ are
independent,
\[
 \Ebb\frac{N_z^{(r)}}b=\pi_z,
 \qquad N_z^{(-r)}\sim
 \operatorname{Binomial}(n-b,\pi_z).
\]
Taking expectation in~\eqref{eq:crossfit} and factorizing fold and complement
terms gives
\[
 \begin{aligned}
 \Ebb\widehat\Psi_K
 &=\sum_z\pi_z\Ebb\bigl[
  \{\operatorname{Binomial}(n(1-1/K),\pi_z)+1\}^{-1/2}\bigr]\\
 &=\Psi_{n(1-1/K)}(\pi).
 \end{aligned}
\]
Couple an $m+1$ trial binomial count as an $m$ trial count plus one
nonnegative Bernoulli variable.  Since $x\mapsto(x+1)^{-1/2}$ is decreasing,
$\Psi_m$ is nonincreasing in $m$.  Therefore
$\Psi_{n(1-1/K)}\ge\Psi_n$.  At $K=5$ the target sample size is $0.8n$.
Dependent blocks do not factorize, which is why the proposition explicitly
restricts the unbiasedness claim to i.i.d. pairs.
\end{proof}

\section{Complete Lower-Bound Proofs}\label{app:lower-proofs}

\begin{proof}[Proof of Proposition~\ref{prop:lower-discrete}]
Index parameters by $\theta\in\{-1,+1\}^M$ and set
\[
 \begin{aligned}
 P_\theta(Y=+R\mid Z=z)&=\frac12+\theta_z\delta,\\
 \delta&=\frac14\min\{1,\sqrt{M/n}\}.
 \end{aligned}
\]
Two neighboring parameters differ at one context.  The Hellinger affinity of
the two Bernoulli laws at that context is $\sqrt{1-4\delta^2}$, so the
affinity for one observation with uniform random context is
\[
 a_1=1-\frac{1-\sqrt{1-4\delta^2}}{M}.
\]
If $n/M\ge1$, then $4\delta^2=M/(4n)$ and
$1-\sqrt{1-x}\le x$ gives $a_1\ge1-1/(4n)$.
Thus the $n$-sample affinity is at least
$(1-1/(4n))^n\ge3/4$.  If $n/M<1$, then $\delta=1/4$ and Bernoulli's
inequality gives an even larger lower bound.  Hence neighboring experiments
have total variation at most $\sqrt{1-(3/4)^2}=\sqrt7/4$.

Assouad's lemma~(Tsybakov 2009) lower-bounds the
expected Hamming error in estimating $\theta$ by $(M/2)(1-\sqrt7/4)$.
The quantifier ranges over arbitrary forecast laws, not only laws
supported on $\{-R,+R\}$, so the reduction to a bit estimate goes
through Kantorovich--Rubinstein duality rather than through a two-point
identity.  For a probability measure $\widehat P_z$ on $\Rbb$ with finite
mean, set
$\widehat p_z:=\bigl(\int y\,d\widehat P_z(y)+R\bigr)/(2R)$.
The identity map is $1$-Lipschitz, so
\[
 \begin{aligned}
 \Wone(\widehat P_z,P_{\theta,z})
 &\ge\Bigl|\int y\,d\widehat P_z(y)-R(2p_{\theta,z}-1)\Bigr|\\
 &=2R\bigl|\widehat p_z-p_{\theta,z}\bigr|,
 \end{aligned}
\]
with $\Wone=\infty$ whenever the mean fails to exist, and with equality
when $\widehat P_z$ is supported on $\{-R,+R\}$.  Thresholding
$\widehat p_z$ at $1/2$ therefore converts any forecast into an
estimator of $\theta_z$, and a sign error implies
$|\widehat p_z-p_{\theta,z}|\ge\delta$.
After averaging over the $M$ contexts,
\[
 \begin{aligned}
 \sup_\theta\Ebb\Wone(\widehat P_Z,P_{\theta,Z})
 &\ge R\delta(1-\sqrt7/4)\\
 &\ge\frac R{12}\min\{1,\sqrt{M/n}\}.
 \end{aligned}
\]
\end{proof}

\begin{proof}[Proof of Proposition~\ref{prop:lower-lipschitz}]
We split the sample range in two.  Assume first $n\le(R/L)^2$.  Take the
spatially constant pair
$P_\pm(Y=+R\mid X=x)=\tfrac12\pm\delta$ with $\delta=\tfrac14n^{-1/2}$:
each member has $\Wone$-Lipschitz constant zero and success probabilities
in $[1/4,3/4]$, so both lie in $\mathcal P(L,R)$.  Because the design
points carry no information about a constant law, this is exactly the
$M=1$ case of the previous proof, and the same affinity--Assouad step
yields risk at least $(R/12)\,n^{-1/2}$.  Since, for $n\le(R/L)^2$,
\[
 \frac{Rn^{-1/2}}{L^{\frac k{k+2}}R^{\frac2{k+2}}n^{-\frac1{k+2}}}
 =\Bigl(\frac{(R/L)^2}{n}\Bigr)^{\frac k{2(k+2)}}\ge1,
\]
the claimed rate holds throughout this regime.  For the remainder of the
proof assume $n\ge(R/L)^2$; the bandwidth chosen below then satisfies
$h\le c_0$, so the cube construction fits inside $[0,1]^k$.

Partition an interior subset of $[0,1]^k$ into $J\asymp h^{-k}$ disjoint
cubes of side $h$.  In cube $j$, place a rescaled bump
$g_j(x)=g((x-c_j)/h)$, where $0\le g\le1$, $g$ is Lipschitz,
$\int g>0$, and $g$ is supported in the open unit cube, so that $g$
vanishes on the cube boundary and the assembled sum below is globally
Lipschitz on $[0,1]^k$ (the cubes are disjoint, so at most one summand
is active at any point).  Define
\[
 \begin{aligned}
 P_\theta(Y=+R\mid X=x)
 &=\frac12+ah\sum_{j=1}^J\theta_jg_j(x),\\
 \theta&\in\{-1,+1\}^J,
 \end{aligned}
\]
with amplitude $a=c_1L/R$ for a small dimensional constant $c_1$.  On
two-point support $\{-R,+R\}$, $\Wone$ between conditional laws equals
$2R$ times the difference in the $+R$ probability, so the map $x\mapsto
P_{\theta,x}$ has $\Wone$-Lipschitz constant at most
$2Ra\operatorname{Lip}(g)\le L$ for $c_1$ small; the constraint $L\le
c_kR$ keeps $ah\le1/4$, hence all probabilities in $[1/4,3/4]$ and every
$P_\theta$ inside $\mathcal P(L,R)$.

Neighboring parameters differ on one cube by $2ahg_j$.  The Bernoulli KL is
bounded by a constant times the squared probability difference on
$[1/4,3/4]$.  Using the upper design-density bound, the $n$-sample neighboring
KL is at most $Cna^2h^{k+2}\asymp n(L/R)^2h^{k+2}$.  Choose
\[
 h=c_0\Bigl(\frac{R^2}{L^2n}\Bigr)^{1/(k+2)}
\]
with $c_0$ small so that this KL, and hence neighboring total variation, is
uniformly below one.

Using the positive lower design-density bound, a wrong bit contributes at
least $ca h^{k+1}$ to integrated absolute probability error.  Assouad's lemma
forces a constant fraction of the $J\asymp h^{-k}$ bits to be wrong in
expectation, so the integrated probability risk is at least $c'ah$.
Bit errors are read off an arbitrary forecast through the same
Kantorovich--Rubinstein reduction as in the proof of
Proposition~\ref{prop:lower-discrete}, which gives
$\Wone(\widehat P_x,P_{\theta,x})\ge2R|\widehat p_x-p_{\theta,x}|$
pointwise in $x$; integrating this inequality against the design
density yields the lower bound
\[
 c''Rah\asymp Lh
 \asymp L^{\frac{k}{k+2}}R^{\frac{2}{k+2}}n^{-\frac1{k+2}},
\]
which reduces to $c''Rn^{-1/(k+2)}$ under the normalization $L\asymp R$.

For completeness, a histogram on cells of side $h$ has integrated
$\Wone$-Lipschitz bias $O(Lh)$ and integrated stochastic error
$O(R(nh^k)^{-1/2})$.  The clamped bandwidth
$h\asymp\min\{1,(R^2/(L^2n))^{1/(k+2)}\}$ attains the max-form rate in both
regimes.  When $n>(R/L)^2$ the interior balance gives the matching upper rate
$L^{k/(k+2)}R^{2/(k+2)}n^{-1/(k+2)}$.  When $n\le(R/L)^2$ the clamp selects
the single-cell choice $h=1$, whose risk is
$O(L+Rn^{-1/2})=O(Rn^{-1/2})$ because $n\le(R/L)^2$ is equivalent to
$L\le Rn^{-1/2}$.  Together the tuned histogram family matches
$\max\{Rn^{-1/2},\,L^{k/(k+2)}R^{2/(k+2)}n^{-1/(k+2)}\}$ at every sample
size, which establishes rate optimality without assigning a vocabulary
parameter to arbitrary estimators.
\end{proof}

\section{Truncation and Companding Details}\label{app:companding-proof}

The main text summarizes these results in Section~\ref{sec:truncation};
the formal statements are as follows.

\begin{corollary}[Tail-probability $=1/B$ rule]\label{cor:C2}
Fix $B$ and minimize the uniform-grid distortion envelope
$h(R)=R/B+T(R)$.  If $|X|$ has a continuous strictly positive density at
the solution, the unique minimizer satisfies $\Pbb(|X|>\Rstar)=1/B$.
\end{corollary}

\begin{theorem}[$\sqrt f$ companding]\label{thm:T3}
Let $f$ be continuous and strictly positive on a compact interval and let
the point density $\lambda$ be continuous with $\inf\lambda>0$.  Fix the
quantizer generated by $\lambda$: cell boundaries are the
$(j/B)$-quantiles of $\lambda$, so the cell containing $x$ has width
$\{B\lambda(x)\}^{-1}+o(B^{-1})$, and each cell reconstructs to its
midpoint.  (Both the construction and the reconstruction rule are needed:
$\lambda$ alone does not determine $\Dq$.)  The
high-resolution absolute reconstruction distortion is
$\Dq(\lambda)=(4B)^{-1}\int f/\lambda+o(B^{-1})$, uniquely minimized
almost everywhere by $\lambda^*\propto\sqrt f$, giving
$\Dq^*=(\int\sqrt f)^2/(4B)+o(B^{-1})$.
\end{theorem}

\begin{corollary}[Power-tail ordering]\label{cor:C5}
Let $X$ have a density that is eventually regular in the tail, in the
sense that $f(x)\asymp|x|^{-(\alpha+1)}$ as $|x|\to\infty$ for some
$\alpha>1$ (which implies $\Pbb(|X|>x)\asymp x^{-\alpha}$; the reverse
implication is false, so the hypothesis is stated on $f$).  Then, with each
scheme's tail truncation accounted for, $\sqrt f$ companding has
reconstruction distortion of order $B^{-1}$, while a uniform grid with
optimized range and equal-mass bins with tail truncation are both of
order $B^{-(\alpha-1)/\alpha}$.  These are reconstruction rates, not
predictive-score rankings.
\end{corollary}

\begin{remark}[Gaussian-type tails]\label{rem:gauss-tail}
For Gaussian-type tails the $1/B$ rule of Corollary~\ref{cor:C2} gives
$\Rstar(B)\asymp\sqrt{\log B}$, a slowly varying radius; it enters
Corollary~\ref{cor:C1} only through the slowly varying factor of the
distortion profile and leaves the exponent unchanged.
\end{remark}

\begin{remark}[Finite-sample output radius]\label{rem:Rstar-finite}
With the input tokenizer fixed, minimizing the output part of the bound
gives the first-order condition
$\Pbb(|Y|>R^*_n)=1/B_{\mathrm{out}}+4\PsiOcc(\pi_{\mathrm{in}})$, a
smaller radius than the $1/B$ rule that relaxes to it as
$\PsiOcc\to0$.  The condition describes an interior optimum only when
the right-hand side is an attainable tail probability, i.e.\
$1/B_{\mathrm{out}}+4\PsiOcc\le1$ and the tail is continuous and
strictly decreasing through that level; otherwise the optimum sits at
the boundary and the grid degenerates.  In tied grids $R$ also rescales the input cells, so
$\PsiOcc$ itself depends on $R$ and the condition no longer applies.
\end{remark}

\begin{proof}[Complete proof of Corollary~\ref{cor:C2}]
The layer-cake identity gives
$T(R)=\int_R^\infty\Pbb(|X|>u)du$.  At every continuity point of the tail,
\[
 \frac{d}{dR}\{R/B+T(R)\}=B^{-1}-\Pbb(|X|>R).
\]
By assumption the tail probability is continuous and strictly decreasing
through $1/B$, so this derivative is negative before the unique crossing and
positive after it.  The crossing is therefore the unique global minimizer and
satisfies $\Pbb(|X|>R^*)=1/B$.
\end{proof}

\begin{proof}[Complete proof of Theorem~\ref{thm:T3}]
The support is compact and $f,\lambda$ are continuous with
$\inf\lambda>0$, so both are uniformly continuous, every cell width is
$O(B^{-1})$ uniformly, and the cell-wise expansions below hold
uniformly over cells.  Consider a small cell
centered at $x$ with width
$\Delta(x)=\{B\lambda(x)\}^{-1}+o(B^{-1})$.  Continuity of $f$ and midpoint
reconstruction give the cell contribution
\[
 f(x)\int_{-\Delta(x)/2}^{\Delta(x)/2}|u|du
 =\frac{f(x)\Delta(x)^2}{4}+o(\Delta(x)^2).
\]
There are $B\lambda(x)dx+o(Bdx)$ cells with centers in $dx$.  Summing the
cell contributions yields
\[
 \Dq(\lambda)=\frac1{4B}\int\frac{f(x)}{\lambda(x)}dx+o(B^{-1}).
\]
Cauchy--Schwarz and $\int\lambda=1$ imply
\[
 \left(\int\sqrt f\right)^2
 =\left(\int\sqrt{f/\lambda}\sqrt\lambda\right)^2
 \le\int f/\lambda.
\]
Equality holds if and only if
$\sqrt{f/\lambda}=c\sqrt\lambda$ almost everywhere, equivalently
$\lambda\propto\sqrt f$.  Normalization fixes the proportionality constant
and substitution gives the displayed optimum in~\eqref{eq:T3}; strict
positivity of $f$ on the compact interval makes $\lambda^*$ admissible
($\inf\lambda^*>0$).
\end{proof}

We now justify the tail-rate statement in Corollary~\ref{cor:C5}.  The
density hypothesis $f(x)\asymp|x|^{-(\alpha+1)}$ integrates to
$\Pbb(|X|>x)\asymp x^{-\alpha}$, so the tail-probability statements
below are available; the hypothesis is placed on $f$ because a tail
probability of order $x^{-\alpha}$ does not by itself pin the density
down pointwise, and the companding rate is driven by $f$.  For
$\alpha>1$ the hypothesis gives $\sqrt f\asymp|x|^{-(\alpha+1)/2}$ with
$(\alpha+1)/2>1$, hence
$\int\sqrt f<\infty$, so the general-density form of
Theorem~\ref{thm:T3} (Zador 1982; Graf and Luschgy 2000)
gives $B^{-1}$ distortion.
For a uniform grid, the $1/B$ tail rule gives
$R^*\asymp B^{1/\alpha}$; both $R^*/B$ and
$T(R^*)\asymp(R^*)^{1-\alpha}$ have order
$B^{-(\alpha-1)/\alpha}$.  In an equal-mass grid, the terminal cells lie at
the same $1/B$ tail quantile.  Their mass times their tail-scale absolute
deviation has this same order, while the interior cells contribute no larger
order.  These calculations concern absolute reconstruction distortion only.

\section{Supplementary Experiments on Output Heads and Selection}\label{app:estimates}

All results below retain the analysis criteria fixed before their runs;
descriptive supplements do not revise them.  Two analytic checks are
reported only here: the exact and Monte Carlo risk agree inside the
band the proof allows, while the discrete risk does not reach its
continuous limit at the predicted rate over the tested range
(artifacts \texttt{p11}, \texttt{p7a}, \texttt{p7b}).

\paragraph{Structured output heads.}
(Artifact \texttt{e4\_supplement}.)
The fixed-basis head supplement fitted fixed-rank Fourier and
cubic B-spline log-density
heads at rank four, $B\in\{8,16,32,64,128\}$, three seeds, and both NLL and
discrete CRPS.  With $M=32$ contexts, the head
parameter counts are $M(B-1)$ for the saturated head, $(B-1)+(M-1)$ for
proportional odds, and $4M$ fixed-basis coefficients for each fixed-basis head;
all heads are full-batch maximum-likelihood fits (closed form or L-BFGS), so
no stochastic-gradient neural sweep is involved.  In the native-parameter regime, the fixed-basis exponents were near zero
or mildly negative.  AR(1)/AR(2)
misspecification used separate population floors for every head--loss pair.
Because no matched-parameter regime was run, this evidence is descriptive;
the prespecified head-separation comparison remains inconclusive.

\paragraph{Scale extension of the head-separation test.}
(Artifacts \texttt{p8}, \texttt{p8-ext}, \texttt{e8\_ext\_family}.)
After observing the point estimates of the head-separation test, we
pre-declared a single scale extension before any extension data existed.  It keeps
the realizable proportional-odds setting, both head definitions, all fit
hyperparameters, the loss, the per-head population floors, and the CI
criterion character-for-character, with exactly four declared changes:
$131{,}072$ pairs instead of $8{,}192$, the grid widened to
$B_{\mathrm{out}}\in\{8,16,32,64,128,256,512\}$, $30$ fresh judgment seeds,
and a new bootstrap seed.  The estimand is the OLS slope of log seed-mean
est-$\Wone$ (the $\Wone$ error against the analytic conditional law) on
$\log B_{\mathrm{out}}$ over the widened grid --- a new
estimand on a new $B$ interval, not a precision replication of the original
test.  The run
was two-phase and results-blind: every fit first had to pass convergence
checks specified in advance (final mean-NLL gradient $\le10^{-6}$, PMF
row-sum deviation $\le10^{-8}$), and scientific quantities were computed
only afterwards.  Saturated softmax:
exponent $-0.0190$ with 95\% seed-cluster bootstrap interval
$[-0.0281,-0.0100]$; proportional odds: $-0.0309$ with
$[-0.0452,-0.0171]$ ($5{,}000$ replicates).  The registered criterion
(structured-head upper endpoint strictly below saturated-head lower
endpoint) is not met; the intervals overlap by $0.0110$.  Neither the
original test nor its extension is confirmed, and two non-confirmations do not constitute evidence
of mechanism absence.  Both comparisons use marginal 95\% intervals with no
multiplicity adjustment across the two judgments; the extension is post-hoc
planning and does not revise the original comparison, which stands at its
original scale.  Descriptively, the proportional-odds head attains
smaller absolute est-$\Wone$ than the saturated head in all $210$ paired
cells, and both exponent intervals now exclude zero (at the original scale the
saturated-head interval included zero); the comparison concerns interval
separation of the scaling exponents, not error-level dominance.  On the
original five-point subgrid $\{8,\dots,128\}$ the extension data give
descriptive slopes $-0.0308$ $[-0.0444,-0.0173]$ (saturated) and $-0.0527$
$[-0.0757,-0.0300]$ (proportional odds); because sample size and seeds
changed simultaneously, this subgrid reading cannot decompose the two
contributions and cannot resolve either comparison.  The full seed-mean
est-$\Wone$ curves are:

\begin{center}
\scriptsize
\setlength{\tabcolsep}{3.5pt}
\begin{tabular}{@{}lccccccc@{}}
\toprule
$B_{\mathrm{out}}$ & 8 & 16 & 32 & 64 & 128 & 256 & 512\\
\midrule
saturated softmax & .00988 & .01011 & .00977 & .00926 & .00928 & .00935 & .00936\\
proportional odds & .00757 & .00760 & .00725 & .00669 & .00672 & .00680 & .00684\\
\bottomrule
\end{tabular}
\end{center}

\paragraph{The calibrated selector across training-set fractions.}
(Artifact \texttt{e5\_e11\_tokenscore}.)
The calibrated selector is the deployable rule of the main text
(Section~\ref{sec:vocab}).  A single coefficient $c=0.1$ was calibrated on synthetic data before any real
evaluation.  The estimate is computed on the prespecified subset alone: the 321 cells at
fractions $\{25,50,100\}\%$, whose median relative
CRPS regret is $0.007659$ (mean $0.034813$) with dataset-bootstrap 95\%
interval $[0,0.024209]$.  This is below the $0.05$ threshold set in
advance.  (The $3.3\%$ quoted in the main text is a different
statistic: the pooled median over the 107 series of
Table~\ref{tab:bexp-b2} under a single 80/20 split.)  The wider fraction grid
$\{1,3,10,30,100\}\%$ enters only the descriptive vocabulary-growth
trend below.  Transfer of one synthetic calibration constant across
heterogeneous datasets remains a limitation.

The five fractions $\{1,3,10,30,100\}\%$ yielded oracle median vocabularies
$16,16,32,32,64$ and nondecreasing per-series choices in 91.59\% of cases.
However, the fitted crossover $n_0$ had interval
$[181.58,119885.87]$, a ratio of 660.23.  The stability rule set in advance therefore
failed: the wider fraction grid is reported only as a qualitative trend and no numeric $n_0$
claim is made.

\paragraph{Vocabulary surgery on a pretrained checkpoint.}
(Artifact \texttt{e8\_stage3}.)
All arms share the \texttt{chronos-t5-tiny} architecture; fine-tuning uses
batch size 32 with 200, 600, and 1200 gradient steps at stages one to three.
Five seeds for each of four configurations were evaluated on all seven
ETTh1 channels.
In the registered comparison, surgery to the theory-selected $V=256$
against the original $V=4096$ gave a median relative normalized-CRPS
delta of $+0.01103$ (channel-cluster 95\% interval
$[-0.08519,+0.07183]$; three seeds, seven channels): the criterion, an
interval strictly below zero, is not met, and this is the estimate
quoted in the main text.
In the later full test, for surgery at $V=1024$ versus the original checkpoint, the median relative
normalized-CRPS delta was $+0.08830$, the mean was $+0.08865$, and the
channel-cluster 95\% interval was $[+0.04145,+0.13438]$; all seven channels
were worse.  Full-test coverage does not change the earlier reading: grafting a
smaller vocabulary onto the pretrained checkpoint did not improve accuracy.
Table~\ref{tab:selected-estimates} summarizes the supplementary rows.

\begin{table}[!htbp]
\centering
\caption{Selected preregistered and descriptive estimates.  The surgery and external-benchmark rows are descriptive only.}
\label{tab:selected-estimates}
\scriptsize
\setlength{\tabcolsep}{11pt}
\begin{tabular}{@{}lrr@{}}
\toprule
Quantity & Estimate & 95\% interval \\
\midrule
Head separation, saturated softmax & -0.02239 & [-0.05088, +0.00314] \\
Head separation, proportional odds & -0.05480 & [-0.10531, -0.00766] \\
Larger scale, saturated softmax & -0.01901 & [-0.02813, -0.01001] \\
Larger scale, proportional odds & -0.03092 & [-0.04519, -0.01713] \\
Calibrated-selector median regret & +0.00766 & [+0.00000, +0.02421] \\
Surgery, theory $V{=}256$ vs.\ 4096 & +0.01103 & [-0.08519, +0.07183] \\
Surgery at $V{=}1024$, full test & +0.08830 & [+0.04145, +0.13438] \\
External benchmark, scratch & +0.11151 & [+0.00389, +0.43995] \\
External benchmark, surgery & +0.11311 & [+0.01761, +0.23637] \\
External benchmark, reset & +0.28261 & [+0.12055, +0.65365] \\
\bottomrule
\end{tabular}
\vspace{2pt}
\parbox{0.96\columnwidth}{\footnotesize Across training-set fractions, 91.59\% of series have nondecreasing oracle vocabulary, but the stability rule set in advance forbids a numeric crossover claim.}
\end{table}

\paragraph{External GIFT-Eval protocol.}
The external protocol pins the GIFT-Eval code and dataset revisions, evaluates
four mechanically selected surgery configurations over all 97 official configurations, and
uses the official native-horizon GluonTS metrics.  Its full-test results are
reported only after a 40-job validation pass specified in advance.  Paired
configuration bootstrap intervals for scratch, surgery, and reset versus the
original checkpoint are $[+0.00389,+0.43995]$, $[+0.01761,+0.23637]$, and
$[+0.12055,+0.65365]$; the corresponding median deltas are $+0.11151$,
$+0.11311$, and $+0.28261$.  All three intervals lie strictly above zero:
on this benchmark every re-tokenized arm is worse than the original
checkpoint.

The runner's aggregate paired-delta CSV contains only missing
values, due to an index-alignment fault in its final aggregation step.  We preserve that raw artifact and reconstruct the audited deltas
directly from the 388 finite per-job metric rows.  The postprocessor accepts
only the exact all-missing failure pattern and rejects partial missingness or
any finite mismatch.  The external results remain descriptive and cannot
change the vocabulary-surgery reading.

\paragraph{Compute and software environment.}
All analytic identities and count-table experiments run on CPU.  The neural
arms (Chronos training and fine-tuning, the Stage-3 full test, and the
GIFT-Eval jobs) use one 24\,GB consumer GPU of the RTX~3090 class on a Linux
host.  The theory harness is pure Python with \texttt{numpy}, \texttt{scipy},
\texttt{pandas}, and \texttt{matplotlib}; the neural arms add
\texttt{torch} together with the pinned Chronos and GIFT-Eval code and
dataset revisions.  Exact package versions, revision hashes, seeds, and
per-experiment run manifests are shipped with the code.

\section{Descriptive Supplements: Occupancy, Selection, and Dual-Grid Surfaces}\label{app:bexp}

\paragraph{Numerical verification of the main bound.}
An executable suite verifies every closed-form ingredient of
Theorem~\ref{thm:T1}: on the matching-table family of
Proposition~\ref{prop:lower-discrete}, the exact risk in units of
$R\,\PsiOcc(\pi)$ lies in $[0.470,0.798]$ over 27{,}000 Monte Carlo
runs, inside the proof-constant band $[0.075,4]$ in every cell
(containment, not sharp constants), and the realized estimation error
stays below $0.273\,R_{\mathrm{out}}\PsiOcc$ across 168 output-grid
settings.

Five further experiment blocks probe mechanism and scope beyond the
confirmatory suite: occupancy
geometry and envelope-based selection, selector regret on real series,
heavy-tail bin densities, dual-grid risk surfaces, and cross-fitting
fold structure.  All blocks are CPU-only on
the same host and software stack, use closed-form or count-based
estimators (no neural training), and ship raw per-run tables.  Each
block below names the released artifact directory that holds its raw
tables.

\paragraph{Occupancy geometry and envelope-based selection.}
(Artifacts \texttt{b1a}, \texttt{b1b}.)
Corollary~\ref{cor:Khalf} replaces the worst-case context count $B^k$ by
the occupancy $K_{1/2}$.  The first sub-block measures how $K_{1/2}$ actually scales.  For consecutive grid
sizes define the local slope
$d_{\mathrm{eff}}(B_1,B_2)=\bigl(\log K_{1/2}(B_2)-\log K_{1/2}(B_1)\bigr)
/(\log B_2-\log B_1)$; the reported $\widehat d$ is the per-seed OLS slope
of $\log K_{1/2}$ on $\log B$ over resolved grid points---points whose
singleton fraction or half-sample slope drift exceeds $0.1$ are flagged
and excluded from the fit but disclosed---with $B\in[8,512]$ for the
analytic white-noise occupancy and $B\in[8,128]$ elsewhere
(Table~\ref{tab:bexp-b1}, Figure~\ref{fig:bexp-b1}a).  The companion
distortion exponent $\widehat s$ used below is fitted by the same
per-seed OLS protocol on the same resolved points, regressing $\log D$
on $\log B$ (so $D\asymp B^{-\widehat s}$); the fixed-range sine arm
gives $\widehat s=1.02$, consistent with the uniform-grid order $R/B$.
White noise
attains the product dimension
($\widehat d\approx k$; analytic occupancy), a one-dimensional sine
manifold stays at $\widehat d=1.04$--$1.06$ for all $k\in\{2,3,5\}$, and
strongly dependent AR(1) contexts sit strictly between
($\widehat d=1.788$ at $\varphi=0.98$ and $1.591$ at $\varphi=0.995$,
$k=2$; the $1/B$ tail rule gives $1.709$ and $1.612$).  These AR(1)
values are finite-resolution slopes, not asymptotic dimensions: the
stationary context law at $k=2$ is a nondegenerate bivariate Gaussian, so
$\dctx=2$ in the limsup sense of Corollary~\ref{cor:C1} and
$d_{\mathrm{eff}}\to2$ as $B\to\infty$.  Near-manifold concentration
lowers the slope over the fitted window, and this finite-$B$ occupancy,
rather than the asymptotic dimension, is what the estimation envelope
charges at practically selected resolutions.  A two-seed Monte Carlo audit reproduces the analytic white-noise
slopes at $k=2$ and $k=3$ ($1.979$, $2.915$) but is underresolved at $k=5$
($1.665$ at $n=10^{6}$ pairs), which is why the white-noise rows use the
analytic product-measure occupancy.  AR($p$) trajectories in this block are
drawn by an experiment-local sampler, so these runs do not depend on the
shared library sampling code.

The second sub-block turns the geometry into vocabulary selection: choose $B$ by
minimizing the empirical bound objective (distortion plus estimation term)
under three envelopes---the naive count $B^k$, the $K_{1/2}$ envelope, and
an exact binomial plug-in for $\Psi_n$.  On AR(1) with $\varphi=0.98$
($k=2$; population-oracle $B^\star=12/16/24$ at
$n=8\text{k}/32\text{k}/128\text{k}$), the $K_{1/2}$ and exact envelopes
select exactly the oracle $B$ in every one of the 30 seeds (median
true-risk regret $0\%$), while the naive count overstates the estimation
term and picks too-small vocabularies ($B=8/8/12$), with median regret
$30.6\%/67.9\%/72.3\%$ (Figure~\ref{fig:bexp-b1}b); paired seed-level
bootstrap intervals for the $K_{1/2}$-minus-naive regret difference are
$[-32.9,-25.0]$, $[-72.7,-60.5]$, and $[-76.8,-59.9]$ percentage points.
On a weakly dependent AR(2) control ($\varphi=(0.4,0.2)$), occupancy is
near full-dimensional, all three envelopes make identical selections, and
the three arms share the same nonzero regret ($19.6\%/49.9\%/38.4\%$;
paired difference $[0,0]$): the refinement helps exactly when occupancy
geometry departs from the product count, and the shared residual regret
reflects bound looseness on AR(2), not selector differences.

Two growth-rate fits are disclosed rather than claimed.  First, the
population-oracle vocabulary (the argmin over the candidate grid of the
across-seed mean risk) is fit as $\log B^\star$ against $\log n$ over
five sample sizes ($n=2\text{k}$--$512\text{k}$): AR(1) with
$\varphi=0.6$ at $k=1$ gives slope $0.329$ against the $n^{1/3}$ law of
Corollary~\ref{cor:C1}; AR(2) at $k=2$ gives $0.192$ against $1/4$; the
sine manifold gives $0.271$ against ${\approx}0.32$ from its fitted
$(\widehat d,\widehat s)=(1.04,1.02)$.  The candidate grid is
half-octave ($\sqrt2$-spaced) and the oracle is quantized to it, so
these five-point slopes carry grid-quantization error and are
descriptive only.  Second, the bound-minimizer trajectory over eight
sample sizes ($n=1024$--$2^{24}$) is fit only over interior selections
(boundary argmins excluded; at least four interior points required):
white noise is insufficient-interior at every $k$---the estimation term
pins the argmin at the lower grid edge $B=8$ for most $n$---while the
interior fits give median slopes $0.246$ ($\varphi=0.98$), $0.250$
($\varphi=0.995$), and $0.250$ (AR(2)) against the per-seed
$1/(\widehat d+2\widehat s)$ predictions $0.265$, $0.280$, and $0.252$;
the naive envelope at $\varphi=0.995$ is seed-unstable (central 95\%
range $[0.18,0.33]$).  Finally, the envelopes in this block consume
occupancy measured from the $2^{20}$-pair occupancy runs---population-scale
$\pi$, not a plug-in at the selection sample size---so this sub-block isolates
envelope shape; end-to-end plug-in selection at the observed $n$ is
what the selector-regret protocols test.

\begin{table}[!htbp]
\centering
\caption{Occupancy geometry (descriptive): occupancy dimension $\hat d$ fitted from local
$\log K_{1/2}$--$\log B$ slopes on a fixed range.  Median and central 95\%
range over 30 sampled trajectories per process ($n{=}10^6$ pairs); white
noise uses the analytic product-measure occupancy.}
\label{tab:bexp-b1}
\small
\begin{tabular}{@{}lccl@{}}
\toprule
Process & $k$ & $\hat d$ & 95\% range \\
\midrule
White noise (analytic) & 2 & 1.991 & --- \\
White noise (analytic) & 3 & 2.987 & --- \\
White noise (analytic) & 5 & 4.979 & --- \\
Sine manifold & 2 & 1.041 & $[1.040,\,1.041]$ \\
Sine manifold & 3 & 1.040 & $[1.040,\,1.041]$ \\
Sine manifold & 5 & 1.057 & $[1.056,\,1.057]$ \\
AR(1), $\varphi=0.98$ & 2 & 1.788 & $[1.788,\,1.845]$ \\
AR(1), $\varphi=0.995$ & 2 & 1.591 & $[1.589,\,1.592]$ \\
\bottomrule
\end{tabular}
\end{table}

\begin{figure}[!htbp]
\centering
\includegraphics[width=\columnwidth]{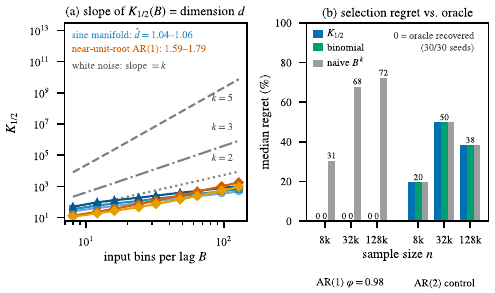}
\caption{Occupancy geometry (descriptive).  (a)~Occupancy $K_{1/2}$ versus $B$ for white
noise (analytic, slope $k$), a one-dimensional sine manifold, and
near-manifold AR(1) contexts at $k=2$.  (b)~Median true-risk selection
regret when the bound objective uses the naive $B^k$ count versus the
$K_{1/2}$ and exact-$\Psi_n$ envelopes, on AR(1) ($\varphi=0.98$) and the
AR(2) control.}
\label{fig:bexp-b1}
\end{figure}

\paragraph{Selector regret on 107 real series.}
(Artifact \texttt{b2}.)
This block extends the registered selector protocol from seven ETTh1 series to 107 real
series (ETTh1 7, Electricity 50, Traffic 50) with candidate
$B\in\{8,16,\dots,1024\}$, the count estimator at $k=1$, tied uniform
grids with the $1/B$ tail rule, and a per-series 80/20 train/test split.
Table~\ref{tab:bexp-b2} reports relative CRPS regret against the
per-series oracle vocabulary.  The calibrated selector keeps the fixed calibration
$\widehat c=0.1$ and reads no validation predictions: it performs 856
tokenizer fits in total and zero model fits or validation predictions,
whereas 3-fold expanding-window cross-validation performs 2{,}568 of each.
The paired selector$-$CV difference has median $0.00$ and mean $+1.86$
percentage points ($n=107$), with an exploratory dataset-cluster bootstrap
interval $[0.00,4.85]$ that touches zero, and per-dataset medians flip
sign (ETTh1 $0.00/5.01$, Electricity $5.59/0.00$, Traffic $0.73/0.55$).
We therefore claim superiority of neither selector.  Descriptively, the
zero-inference rule stays within a few percentage points of
validation-based selection at one third of the tokenizer fits and none of
the model fitting, and both selectors concentrate their choices on
$B\in\{32,64\}$.  The selector-regret reading is unchanged.

\begin{table}[!htbp]
\centering
\caption{Selector regret (descriptive): relative CRPS regret (\%) against the per-series
oracle vocabulary over 107 real series (ETTh1 7, Electricity 50, Traffic 50;
candidate $B\in\{8,16,\dots,1024\}$, count estimator, $k{=}1$).  The
selector-regret reading is unchanged.}
\label{tab:bexp-b2}
\scriptsize
\setlength{\tabcolsep}{3.5pt}
\begin{tabular}{@{}lrrrrr@{}}
\toprule
Selector & Median & Mean & P90 & P95 & Oracle \% \\
\midrule
Calibrated selector ($\hat c=0.1$, fixed) & 3.28 & 3.83 & 7.79 & 9.69 & 22.4 \\
3-fold expanding-window CV & 0.00 & 1.97 & 5.01 & 9.53 & 58.9 \\
20\% inner holdout & 0.00 & 1.70 & 3.38 & 7.12 & 70.1 \\
fixed $B{=}32$ & 3.28 & 4.79 & 7.79 & 9.69 & 22.4 \\
fixed $B{=}64$ & 0.00 & 1.32 & 2.60 & 5.71 & 73.8 \\
fixed $B{=}256$ & 48.16 & 53.76 & 80.35 & 94.40 & 0.0 \\
\bottomrule
\end{tabular}
\vspace{2pt}
\parbox{0.97\columnwidth}{\footnotesize Paired selector$-$CV
difference: median 0.00\,pp, mean
$+1.86$\,pp ($n{=}107$); exploratory
dataset-cluster bootstrap 95\% CI $[0.00, 4.85]$\,pp (3
clusters).  Per-dataset medians (selector/CV): ETTh1
0.00/5.01, Electricity
5.59/0.00, Traffic
0.73/0.55.}
\end{table}

\paragraph{Post-hoc audits of the selector: theorem constant and
cross-fit distortion.}
(Artifact \texttt{b2\_posthoc\_audits}.)
Two descriptive audits, run after the main analyses were complete, vary the two
calibrated ingredients of the calibrated-selector arm; neither belongs to a
protocol specified in advance and neither changes any conclusion.  Every
variant is priced on the same test surface against the same
per-series oracle, and the audit first reproduces the original arm
exactly: recomputed full-prefix components match the original
$\widehat D_{\mathrm{out}}$, $\widehat R$, $\widehat\Psi$ to relative
deviation below $10^{-12}$, and the $\widehat c=0.1$ anchor recovers
all 107 original selections and regrets.  (i)~\emph{Constant ablation.}
Replacing $\widehat c=0.1$ in the score
$\widehat D_{\mathrm{out}}+c\,\widehat R\,\widehat\Psi$ by the raw
envelope constant $c=4$, or by the tied-grid normalization
$c=4/(1+2\widehat\Lambda_{\mathrm{tot}})$ with
$\widehat\Lambda_{\mathrm{tot}}$ estimated as the lag-one
autocorrelation magnitude of the training prefix (exact for stationary
AR(1); realized $c\in[1.34,1.73]$ since median
$\widehat\Lambda_{\mathrm{tot}}$ runs $0.85$--$0.92$ per dataset),
drives the selector to $B=8$ on essentially every series ($107/107$
and $106/107$) and raises pooled median regret from $3.3\%$ to
$64.7\%$ under $c=4$ and $62.5\%$ under the tied-grid normalization
(regrets are reported throughout as percentages of the per-series
oracle CRPS, the scale used in Table~\ref{tab:bexp-b2} and in the
main text; the latter quotes the tied-grid figure).  The score
\emph{shape} stays informative at the
calibrated constant: the median within-series Spearman correlation
between score and test CRPS across the eight candidate $B$ is $0.93$,
falling to $0.48$ under either theorem constant.  This quantifies the
reading of Section~\ref{sec:vocab}---the bound supplies the functional
form; its constant must be calibrated.  (ii)~\emph{Cross-fit
distortion.}  Replacing the full-prefix $\widehat D_{\mathrm{out}}$ by
a five-block chronological cross-fitted version (tokenizer refit on the
four complementary blocks, reconstruction error on the held block)
changes the selection on one series of 107 and leaves pooled median
regret unchanged at $3.3\%$, so same-sample optimism of the distortion
plug-in is not load-bearing.  A deliberately cruder arm that computes
all three components fully out of fold---occupancy estimated on single
held blocks of size $n/5$---moves 51 of 107 series down one grid step
(none up) and raises median regret to $7.9\%$.  This is consistent
with the fold-structure block, where the five-fold $\widehat\Psi_K$ keeps the effective
occupancy sample at $0.8n$ (Proposition~\ref{prop:crossfit}) and the
median selection shift is zero: cross-fitting the occupancy statistic
is harmless; estimating occupancy on a five-fold smaller subsample is
what pushes vocabularies down.

\paragraph{Heavy-tail bin-density designs end to end.}
(Artifact \texttt{b3}.)  This block tests the $\sqrt f$-companding rule of Theorem~\ref{thm:T3}
beyond its reconstruction scope on Student-$t$ AR(1) with
$\nu\in\{3,5,10\}$, $n$ up to $128$k, and $B\in\{32,64,128,256\}$ (36
cells, 30 seeds).  Three bin designs compete: uniform, equal-mass
quantile, and $\sqrt f$-companding with a KDE plug-in density.
Table~\ref{tab:bexp-b3} counts the cells in which each design attains
the best seed-averaged value of each metric.  The companded design wins
the quantization-distortion metric $D_q$ in all 36 cells, consistent
with Theorem~\ref{thm:T3} (which is asymptotic and assumes the oracle
density, so it does not predict finite-$B$ dominance for a KDE plug-in);
the predictive metrics dissociate (est-$\Wone$: uniform 18, KDE 11,
quantile 7; raw CRPS: quantile 24, KDE 10, uniform 2).  An integration-grid audit of the est-$\Wone$ pipeline, specified in
advance, failed its $0.1\%$
reproducibility threshold (observed $0.70$--$0.84\%$), so est-$\Wone$
differences below roughly $0.8\%$ carry no interpretation; the $D_q$ and
CRPS columns are unaffected.  The block supports Theorem~\ref{thm:T3} at its stated
reconstruction scope and cautions against reading it as a predictive-CRPS
design rule under heavy tails.

\begin{table}[!htbp]
\centering
\caption{Heavy-tail designs (descriptive): number of the 36 heavy-tail cells
(Student-$t$ AR(1); $\nu\in\{3,5,10\}$, $n$ up to $128$k,
$B\in\{32,\dots,256\}$) in which each bin design attains the best
seed-averaged value of each metric.}
\label{tab:bexp-b3}
\small
\begin{tabular}{@{}lccc@{}}
\toprule
Bin design & $D_q$ & est-$\Wone$ & CRPS \\
\midrule
uniform & 0 & 18 & 2 \\
quantile & 0 & 7 & 24 \\
$\sqrt{f}$-companding (KDE) & 36 & 11 & 10 \\
\bottomrule
\end{tabular}
\vspace{2pt}
\parbox{0.97\columnwidth}{\footnotesize An integration-grid
audit of the est-$\Wone$ pipeline failed its $0.1\%$ reproducibility
threshold (observed 0.70--0.84\%), so est-$\Wone$ differences below
$\approx$0.8\% are not interpreted.}
\end{table}

\paragraph{Dual-grid risk surfaces.}
(Artifact \texttt{b5}.)  This block measures the two-dimensional risk surface over separate input
and output grids---the two design variables of
Theorem~\ref{thm:T1}---varied jointly for the first time.  Four processes cover the
registered geometries (AR(1) $\varphi=0.6$ at $k=1$; AR(1)
$\varphi=0.98$ at $k=2$, concentrated occupancy; Student-$t$ AR(1) with
$\nu=3$ at $k=1$, heavy tail; AR(2) $(0.4,0.2)$ at $k=2$,
full-dimensional control), each on all $48$ cells of
$B_{\mathrm{in}}\in\{4,\dots,128\}\times
B_{\mathrm{out}}\in\{4,\dots,512\}$ at
$n\in\{8\text{k},32\text{k},128\text{k}\}$ with $30$ seeds
($17{,}280$ count fits).  Both grids share one fixed per-process range
(the $99.9\%$ quantile of a long stationary presample) rather than the
$1/B$ rule, so the surface is not confounded by a $B$-dependent range;
the estimator is the count-table estimator in a clipped-tail variant,
with input and output grids sharing one clipped quantizer: out-of-range
values on either grid are assigned to the nearest edge bin, so input
contexts carry no overflow tokens, the output vocabulary is exactly
$B_{\mathrm{out}}$ with no overflow tokens, and
the smoothed conditional
$\widehat p(j\mid z)=(N_{zj}+1/B_{\mathrm{out}})/(N_z+1)$ carries total
pseudocount one and sums to one exactly; unvisited contexts predict the
uniform law.  The main-text estimator instead reserves two overflow
tokens ($V_{\mathrm{out}}=B_{\mathrm{out}}+2$, prior mass
$1/V_{\mathrm{out}}$).  On the output side the two conventions differ
only in which cell absorbs the tail mass, which changes the distortion
accounting; on the input side clipping additionally merges tail
observations into the edge contexts and thereby perturbs the context
distribution $\pi$ slightly.  The dual-grid block is thus a clipped-grid instance of the
same occupancy mechanism rather than an exact replication of the
overflow-token convention.  The primary metric is est-$\Wone$
against the analytic conditional law on $256$ evaluation histories,
drawn once per (process, $n$, seed) from the stationary law and reused
across every grid cell: within a seed, free and tied cells are scored
on identical histories, and across seeds the draws are independent, so
the $30$-seed paired bootstrap intervals already include
history-sampling variation.  That bootstrap resamples the $30$ seeds
with replacement, averages their risk surfaces, and then
\emph{re-selects both the free minimizer and the best tied cell on the
resampled surface} before forming the relative improvement, so its
interval carries the uncertainty in where the minimum sits rather than
conditioning on the point-estimate minimizer; ties are resolved at
relative tolerance $10^{-12}$ and then lexicographically in
$(B_{\mathrm{in}},B_{\mathrm{out}})$.  Endpoints are the $2.5\%$ and
$97.5\%$ quantiles of $10{,}000$ replicates (percentile method), under
a generator seeded deterministically per (process, $n$, metric).  Propagating the recorded per-history
dispersion to the $30$-seed free-versus-tied gap---conservatively,
ignoring the cancellation from shared histories---bounds the
history-sampling standard error by $2$--$15\%$ of the gap across the
$12$ (process, $n$) cells.  Held-out CRPS on $4{,}096$ pairs is
secondary.  A
reproducibility audit of this pipeline at production settings observed
at most $0.073\%$, so the $0.8\%$ interpretation line of the heavy-tail block is
retained unchanged.

Figure~\ref{fig:bexp-b5-main} shows the compact summary (one
est-$\Wone$ panel per process at $n=32$k); Table~\ref{tab:bexp-b5} and
Figures~\ref{fig:bexp-b5}--\ref{fig:bexp-b5-bound} report the full
across-seed mean surfaces, one figure per metric.  In every one of the $12$ (process, $n$)
cells the free minimizer has $B_{\mathrm{in}}$ strictly coarser than
$B_{\mathrm{out}}$, and the seed-paired free-versus-tied improvement in
est-$\Wone$ is $14.8$--$37.5\%$, with bootstrap $95\%$ intervals far
above the $0.8\%$ line; no near-minimal cell lies on the
$B_{\mathrm{in}}>B_{\mathrm{out}}$ side, so the prespecified reversal
condition is not met.  The result is boundary-censored: every
near-minimal set $\{S\le1.01\min S\}$ touches the upper output edge
$B_{\mathrm{out}}=512$ (and the heavy-tail process at $n=128$k also
sits at the input edge $128$), so the block supports the
coarse-input/fine-output direction without identifying an interior
output-grid optimum, and no finite $B_{\mathrm{out}}$ recommendation is
read from it.  The secondary CRPS improvements are far smaller
($0.04$--$3.6\%$), consistent with the metric dissociation documented
in the heavy-tail block.  Spearman correlation between the population-occupancy bound
surface $g=\widehat D_{\mathrm{out}}
+2\Lambda_{\mathrm{tot}}\widehat D_{\mathrm{in}}
+4R_{\mathrm{out}}\widehat\Psi$ and the risk surface ranges from
$0.28$ (the concentrated-occupancy process) to $0.88$; the bound remains
a mechanism-level object, not a cell-level predictor.

\paragraph{Post-hoc tied-diagonal extension.}
In three of the twelve est-$\Wone$ cells the best \emph{tied} grid sits
at the diagonal cap $B=128$ of the original design, so the tied optimum
could be understated and the free-versus-tied improvement overstated.  A
post-hoc extension outside that design adds tied cells
$B\in\{256,512\}$ under the identical protocol (same per-seed data,
radii, and evaluation sets; anchor cells reproduce the original CSV
bit-exactly, and all $720$ extension cells share the original data
hashes).  In two of the three capped cells (heavy tail at $n{=}32$k,
light tail at $n{=}128$k) the tied diagonal rises immediately beyond
$128$, leaving the original numbers unchanged.  For the heavy-tail process
at $n{=}128$k the tied optimum moves to the interior value $B{=}256$
($0.0851$ versus $0.0911$ at $128$) and the improvement decreases from
$24.6\%$ to $19.2\%$ (paired bootstrap $95\%$ interval
$[18.1,20.3]\%$).  After the extension all twelve tied optima are
interior, no extended tied cell beats any free minimizer, the secondary
CRPS rows are unchanged, and the $14.8$--$37.5\%$ improvement band keeps
both endpoints; the boundary censoring that remains is the
$B_{\mathrm{out}}{=}512$ output edge on the free side discussed above.

\begin{table}[!htbp]
\centering
\caption{The three cap-limited est-$\Wone$ cells before and after the
post-hoc tied-diagonal extension to $B\in\{256,512\}$.  Risks are
across-seed mean tied optima; the interval is the seed-paired bootstrap
$95\%$ range for the extended improvement.}
\label{tab:bexp-b5-ext}
\scriptsize
\setlength{\tabcolsep}{2.5pt}
\begin{tabular}{@{}lccccc@{}}
\toprule
& \multicolumn{2}{c}{Original (cap $128$)} &
  \multicolumn{3}{c}{Extended (cap $512$)} \\
\cmidrule(lr){2-3}\cmidrule(lr){4-6}
Cell & $B$ / risk & impr. & $B$ / risk & impr. & $95\%$ CI \\
\midrule
P-ht, $32$k  & $128$ / $0.1346$ & $16.9\%$ & $128$ / $0.1346$ & $16.9\%$ & $[15.8,17.9]\%$ \\
P-ht, $128$k & $128$ / $0.0911$ & $24.6\%$ & $256$ / $0.0851$ & $19.2\%$ & $[18.1,20.3]\%$ \\
P-lt, $128$k & $128$ / $0.0403$ & $19.6\%$ & $128$ / $0.0403$ & $19.6\%$ & $[18.6,20.6]\%$ \\
\bottomrule
\end{tabular}
\end{table}

\begin{table*}[!tp]
\centering
\caption{Dual-grid surfaces (descriptive): free dual-grid minimizer of the across-seed
mean est-$\Wone$ surface versus the best tied grid
($B_{\mathrm{in}}=B_{\mathrm{out}}$), with the seed-paired relative
improvement $(R_{\mathrm{tied}}-R_{\mathrm{free}})/R_{\mathrm{tied}}$.
Process codes: P-lt = light-tail AR(1) $\varphi{=}0.6$, P-cc =
concentrated-occupancy AR(1) $\varphi{=}0.98$, P-ht = heavy-tail
Student-$t$ AR(1) ($\nu{=}3$), P-fd = full-dimensional AR(2).
$|N|$ is the size of the near-minimal set $\{S\le1.01\min S\}$ and the
last two columns give its $B_{\mathrm{in}}$ and $B_{\mathrm{out}}$
extents.  Every near-minimal set touches the $B_{\mathrm{out}}=512$
grid edge (boundary censoring).  Original grid design: the tied
diagonal is capped at $B{=}128$; Table~\ref{tab:bexp-b5-ext} reports
the post-hoc uncapped tied optima for the three capped cells.}
\label{tab:bexp-b5}
\scriptsize
\setlength{\tabcolsep}{4pt}
\begin{tabular}{llrrrrrr}
\toprule
Process & $n$ & Free $(B_{in},B_{out})$ & Tied $B$ & Improve (\%) & $|N|$ & $B_{in}$ range & $B_{out}$ range \\
\midrule
P-cc & 8,000 & (32, 512) & 32 & 14.78 & 2 & [32, 32] & [256, 512] \\
P-cc & 32,000 & (32, 512) & 32 & 22.51 & 2 & [32, 32] & [256, 512] \\
P-cc & 128,000 & (64, 512) & 64 & 16.94 & 1 & [64, 64] & [512, 512] \\
P-fd & 8,000 & (8, 512) & 16 & 34.59 & 3 & [8, 8] & [128, 512] \\
P-fd & 32,000 & (16, 512) & 16 & 37.48 & 2 & [16, 16] & [256, 512] \\
P-fd & 128,000 & (16, 512) & 32 & 34.89 & 2 & [16, 16] & [256, 512] \\
P-ht & 8,000 & (64, 512) & 64 & 19.64 & 1 & [64, 64] & [512, 512] \\
P-ht & 32,000 & (64, 512) & 128 & 16.87 & 1 & [64, 64] & [512, 512] \\
P-ht & 128,000 & (128, 512) & 128 & 24.56 & 1 & [128, 128] & [512, 512] \\
P-lt & 8,000 & (32, 512) & 32 & 21.75 & 2 & [32, 32] & [256, 512] \\
P-lt & 32,000 & (32, 512) & 64 & 15.31 & 2 & [32, 32] & [256, 512] \\
P-lt & 128,000 & (64, 512) & 128 & 19.63 & 1 & [64, 64] & [512, 512] \\
\bottomrule
\end{tabular}

\end{table*}

\begin{figure*}[!tp]
\centering
\includegraphics[width=0.88\textwidth]{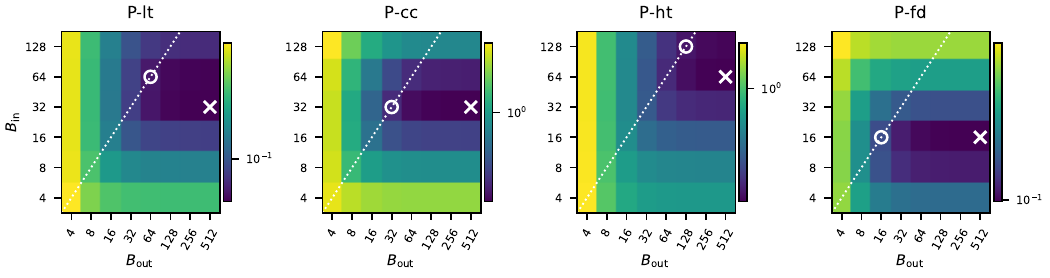}
\caption{Dual-grid risk over independent input/output resolutions on
four synthetic processes at $n=32$k (log color).  Cells are
est-$\Wone$ against the analytic conditional law on $256$ evaluation
histories shared within a seed, not a closed-form risk; the
history-sampling standard error is bounded by $2$--$15\%$ of the
free-versus-tied gap.  $\odot$: best tied
grid on the diagonal; $\times$: free-grid minimum.  Every minimum pairs
a coarse input with a fine output grid; untying wins $14.8$--$37.5\%$.}
\label{fig:bexp-b5-main}
\end{figure*}

\begin{figure*}[!tp]
\centering
\includegraphics[width=0.68\textwidth]{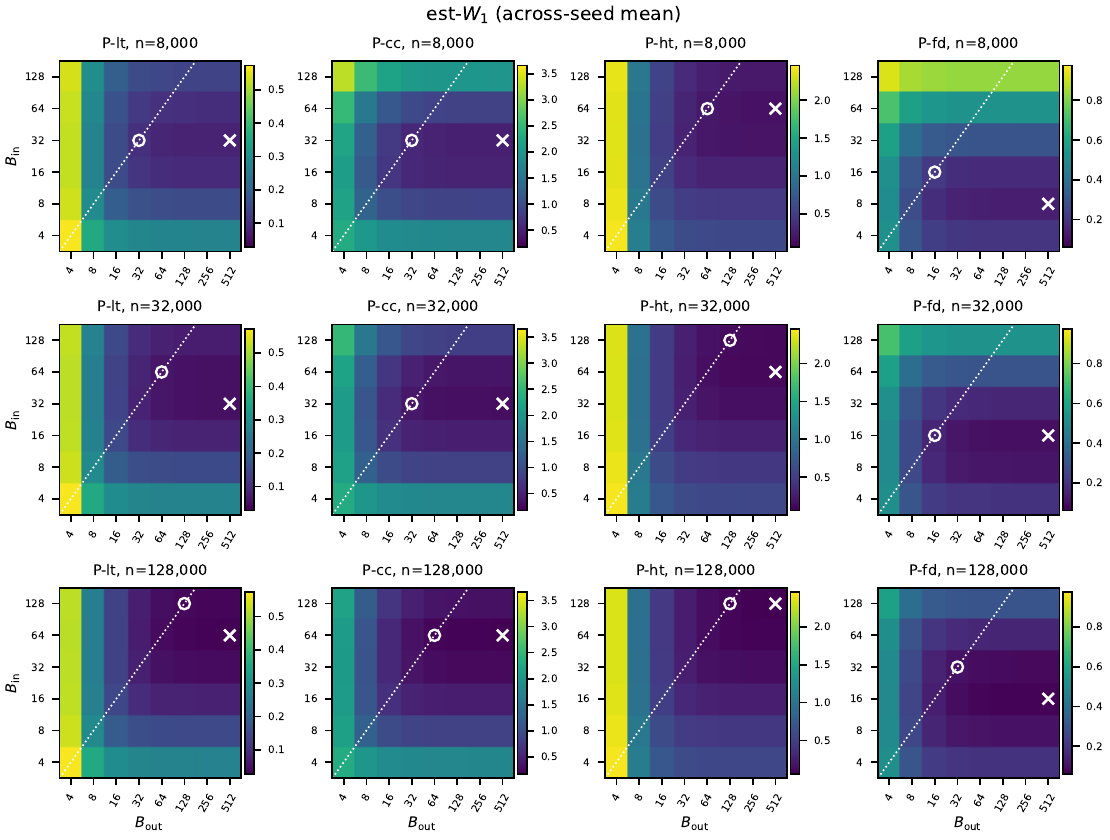}
\caption{Dual-grid surfaces (descriptive): across-seed mean est-$\Wone$ on the
$(B_{\mathrm{in}},B_{\mathrm{out}})$ grid.  Columns are the four
processes, rows the sample sizes
$n\in\{8\text{k},32\text{k},128\text{k}\}$, and the color scale is
shared within each column.  The dotted line is the tied diagonal
$B_{\mathrm{in}}=B_{\mathrm{out}}$; the white cross marks the free grid
argmin and the white circle the best tied cell.  All est-$\Wone$
argmins lie on the $B_{\mathrm{out}}>B_{\mathrm{in}}$ side and touch
the $B_{\mathrm{out}}=512$ edge.}
\label{fig:bexp-b5}
\end{figure*}

\begin{figure*}[!tp]
\centering
\includegraphics[width=0.68\textwidth]{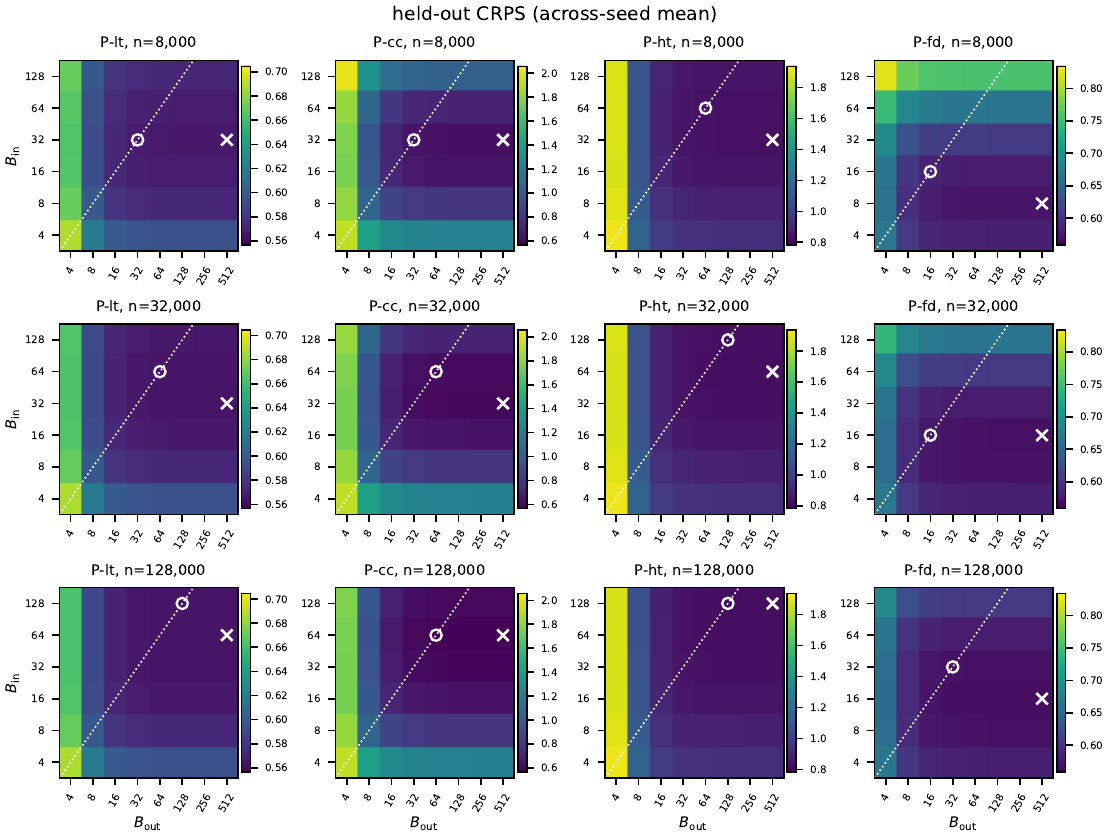}
\caption{Dual-grid surfaces (descriptive): across-seed mean held-out CRPS on the same
grid; layout and markers as in Figure~\ref{fig:bexp-b5}.  The CRPS
surfaces are much flatter than est-$\Wone$, consistent with the
$0.04$--$3.6\%$ secondary improvements and the metric dissociation
documented in the heavy-tail block.}
\label{fig:bexp-b5-crps}
\end{figure*}

\begin{figure*}[!tp]
\centering
\includegraphics[width=0.68\textwidth]{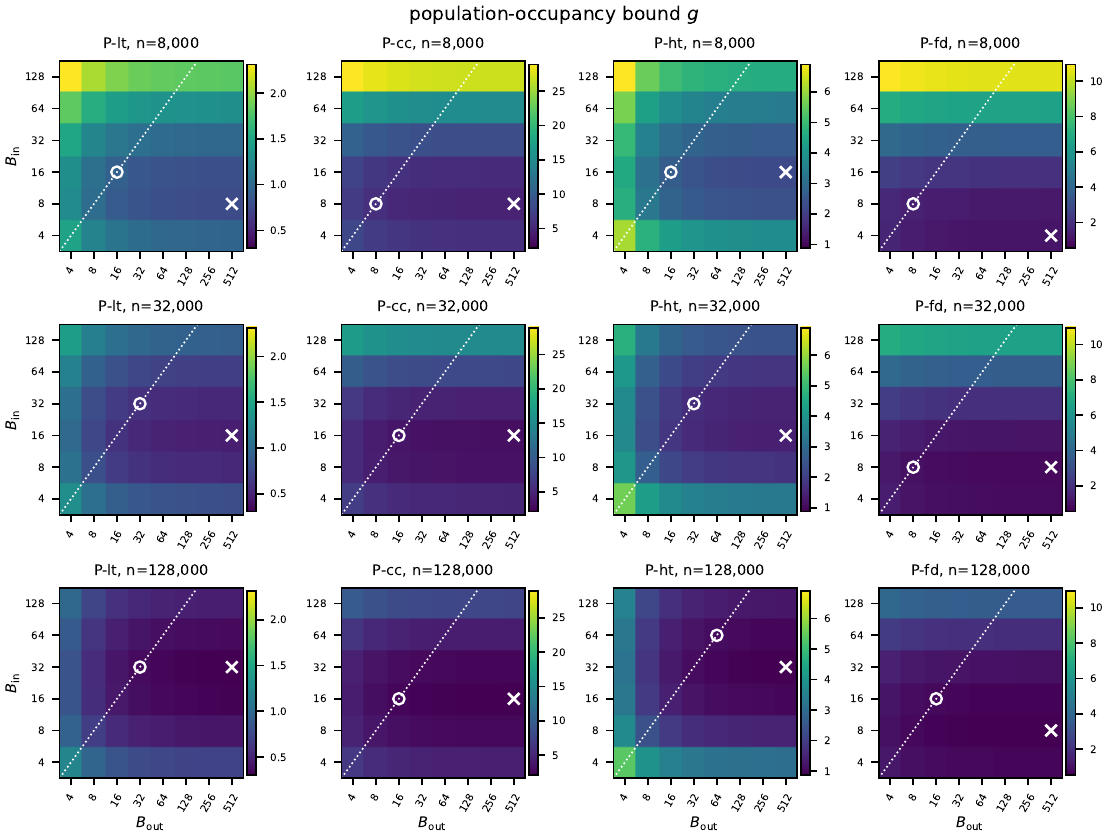}
\caption{Dual-grid surfaces (descriptive): population-occupancy bound surface
$g=\widehat D_{\mathrm{out}}+2\Lambda_{\mathrm{tot}}\widehat
D_{\mathrm{in}}+4R_{\mathrm{out}}\widehat\Psi$ on the same grid; layout
and markers as in Figure~\ref{fig:bexp-b5}.  The bound is a
mechanism-level object: its Spearman correlation with the risk surface
ranges from $0.28$ to $0.88$ across processes.}
\label{fig:bexp-b5-bound}
\end{figure*}

\paragraph{Fold structure and thinning sensitivity of
$\widehat\Psi_K$.}
(Artifact \texttt{b6}.)  This block probes the dependent-fold caveat of
Proposition~\ref{prop:crossfit} on the same $107$ real series
(candidate $B\in\{8,\dots,1024\}$, count estimator at $k=1$, tied
uniform grids, fixed $\widehat c=0.1$).  For each series the five-fold
$\widehat\Psi_K$ is computed under $30$ random fold assignments and
under one deterministic blocked (contiguous) assignment, and the entire
selection pipeline is repeated on $q$-thinned pair sets that keep every
$q$-th transition ($q\in\{1,2,4,8,16\}$, all offset classes).
Table~\ref{tab:bexp-b6} reports the prespecified series-level
reduction at $q=1$.  Blocked folds shift $\widehat\Psi_K$ upward by a
median $1.3$--$8.8\%$ depending on dataset---the direction expected if
random folds let neighboring windows leak across the split---but far
below the $25\%$ threshold set in advance; the median selected
vocabulary and the median selector regret gap are both zero with
degenerate bootstrap intervals, the median across-$B$ rank correlation
between the two $\widehat\Psi_K$ profiles is $1.0$ for every dataset
and $q$, and median relative selector regret at $q=1$ stays below
$0.7\%$ under both fold schemes on every dataset.  These levels are
not comparable with Table~\ref{tab:bexp-b2}: the pipeline of this
block selects $B=128$ at the median on every dataset, whereas the
selector-regret block selects $B=32$ on 105 of 107 series.  The selector
evidence of the selector-regret block is therefore not materially sensitive to fold
structure under this protocol.  Thinning, by contrast, is not a free
dependence correction: the $q$-specific oracle CRPS deteriorates
monotonically in $q$, by a median $10.4\%$ (ETTh1), $31.4\%$
(Electricity), and $38.3\%$ (Traffic) at $q=16$ relative to $q=1$.  A
synthetic audit with a population reference (AR(1)
$\varphi\in\{0.6,0.98\}$ at $k=2$) bounds the cross-fit inflation
itself: median cross-fit/population $\widehat\Psi$ ratios span
$1.003$--$1.124$ across these cells.  No conclusion changes.

\begin{table*}[!tp]
\centering
\caption{Fold structure (descriptive): prespecified series-level fold-structure
reduction at $q=1$---median blocked/random $\widehat\Psi_K$ ratio,
median $\log_2$ shift of the selected vocabulary, and median selector
regret gap (percentage points), with series-bootstrap $95\%$ intervals
(ETTh1 has seven series; its interval is exploratory).  G1/G2/G3 are
the prespecified conditions (ratio $\ge1.25$, shift $\ge1$, gap
$>0$); none fires.}
\label{tab:bexp-b6}
\scriptsize
\setlength{\tabcolsep}{4pt}
\begin{tabular}{lcccc}
\toprule
Dataset & $\widehat\Psi_{block}/\widehat\Psi_{rand}$ & $\log_2(B_r/B_b)$ & Regret gap (pp) & G1/G2/G3 \\
\midrule
ETTh1 & 1.088 [1.063, 1.113] & 0.000 [0.000, 0.000] & 0.00 [0.00, 0.00] & 0/0/0 \\
Electricity & 1.038 [1.029, 1.049] & 0.000 [0.000, 0.000] & 0.00 [0.00, 0.00] & 0/0/0 \\
Traffic & 1.013 [1.010, 1.018] & 0.000 [0.000, 0.000] & 0.00 [0.00, 0.00] & 0/0/0 \\
\bottomrule
\end{tabular}

\end{table*}

\section{Dual-Grid and Input-Tolerance Tables}\label{app:tables}

This section backs the claims of the main-paper evaluation section that
are reported there in summary form.  Training recipe for both
architectures: context length 128, one-step target, AdamW at
$5\times10^{-4}$, batch 32, 1{,}200 steps, segmented input/output
embeddings with output-segment logit masking, five seeds (6501--6505)
per cell.  Evaluation uses 1{,}000 uniformly spaced test windows per
channel, normalized CRPS against the per-channel train-split mean
absolute deviation about the train mean (the normalization stated in
the main text), and a channel-cluster bootstrap with 10{,}000
replicates at 95\%.
Intervals cluster at the channel level; the ETT datasets contribute
seven channels each, so their intervals rest on few clusters and should
be read accordingly.  All interval-bearing contrasts are fixed pairwise
comparisons specified in advance.  In the factorial arms these are the
two cells $(V_{\mathrm{in}},V_{\mathrm{out}})=(256,256)$ and
$(256,1024)$, each against the fine--fine cell $(4096,4096)$; both
therefore move the input and the output grid together, and neither is a
within-row output comparison against $(256,4096)$.  The masking arm adds
the contrast $S$.  The ``excess'' column of the main-text
factorial table reports a different, data-selected quantity---the excess
of $(256,4096)$ over the best cell of the $V_{\mathrm{in}}{=}256$
row---and is descriptive: no interval is attached to it.  The markers
of that table are not the two tests above: they are within-row
output-only tests against $(256,4096)$, reported in full in
Section~\ref{app:extra}.

The interval procedure is the following.  Within a cell, the five
training seeds are averaged per channel, giving one normalized-CRPS
value per channel; seeds are averaged rather than resampled, so
seed-to-seed variation does not enter the interval.  Each of the
$10{,}000$ replicates draws channels with replacement, at the observed
channel count, and records the median over the drawn channels.
Endpoints are the empirical $2.5\%$ and $97.5\%$ quantiles of those
medians---the percentile method, with no bias correction or
acceleration.  The generator is re-seeded at $918281$ for every cell,
so all cells share one index matrix; a contrast between two cells is
therefore formed replicate by replicate on common resamples, which is
what makes its interval a paired one.  Where a contrast references the
row-best cell, that cell is fixed at its point-estimate minimizer and
is \emph{not} reselected inside the replicates, so such an interval
would omit selection uncertainty; those comparisons are reported
without intervals.  Tables~\ref{tab:surface-encdec}
and~\ref{tab:surface-dec} report the full factorial surfaces,
Table~\ref{tab:p15} the replication contrasts, Table~\ref{tab:h96} the
multi-step re-evaluation with Table~\ref{tab:h96-metrics} giving the
same re-evaluation under the two deterministic point scores, and
Tables~\ref{tab:tolerance}
and~\ref{tab:tolerance-t5} the input-tolerance curves of all nine
pretrained models---the five outside the Chronos-T5 family and the four
inside it, respectively.

\paragraph{The ETTh1 budget-shift pilot.}
The scratch replication of Table~\ref{tab:p15} extends the earlier
ETTh1 pilot (artifact \texttt{p12})---whose budget-shift holdout
supplies the ETTh1 contrast quoted in the main text: median relative
CRPS delta $-9.4\%$ for $V{=}1024$ against $V{=}4096$ (channel-cluster
$95\%$ CI $[-11.5\%,-6.5\%]$; five seeds, seven channels).

Table~\ref{tab:ledger} reports the occupancy audit of this training
pool that the main-text ledger discussion summarizes.  Cells are
\emph{marginal} single-token bins: the input side counts every token
occurrence that updates an input-embedding row ($38{,}400$ windows
$\times128$ positions $=4{,}915{,}200$), the output side one label per
window ($38{,}400$).  This is the per-parameter accounting a sequence
model faces, transferring the theorem's per-cell principle; it is
\emph{not} the full-context functional $\PsiOcc$ of
Theorem~\ref{thm:T1}.  At this scale nearly every 128-token context is
unique, so the full-context envelope is vacuous ($\Khalf\approx n$):
rich sequence models are system-level tests of the accounting, not
instances of the count-table theorem.

\begin{table}[!htbp]
\centering
\caption{The sample-budget ledger.  Occupancy grows proportionally on
both sides ($\Khalf/B\approx0.13$), so the envelope
$\sqrt{\Khalf/(n+1)}$ is set by each side's own budget $n$; the
${\approx}11\times$ gap is $\sqrt{4{,}915{,}200/38{,}400}=11.3$.}
\label{tab:ledger}
\small
\setlength{\tabcolsep}{2pt}
\begin{tabular}{@{}llrrr@{}}
\toprule
Side & & $V{=}256$ & $V{=}1024$ & $V{=}4096$ \\
\midrule
Input & occupied cells & $63\%$ & $52\%$ & $43\%$ \\
\ ($n{=}4{,}915{,}200$) & $\Khalf/B$ & $0.130$ & $0.129$ & $0.127$ \\
 & envelope & $0.26\%$ & $0.52\%$ & $1.03\%$ \\
\midrule
Output & occupied cells & $40\%$ & $31\%$ & $25\%$ \\
\ ($n{=}38{,}400$) & $\Khalf/B$ & $0.137$ & $0.133$ & $0.127$ \\
 & envelope & $3.0\%$ & $5.9\%$ & $11.6\%$ \\
\bottomrule
\end{tabular}
\end{table}

\begin{table}[!htbp]
\centering
\caption{Full $3\times3$ dual-grid surface, encoder--decoder: median normalized CRPS across channels, five seeds per cell.  Rows are input vocabularies, columns output vocabularies.  Lower is better; the per-dataset minimum is in bold.}
\label{tab:surface-encdec}
\scriptsize
\setlength{\tabcolsep}{4pt}
\begin{tabular}{@{}llccc@{}}
\toprule
Dataset & $V_{\mathrm{in}}$ & $V_{\mathrm{out}}{=}256$ & $V_{\mathrm{out}}{=}1024$ & $V_{\mathrm{out}}{=}4096$ \\
\midrule
ETTh1 & 256 & 0.5243 & \textbf{0.5160} & 0.5649 \\
 & 1024 & 0.5288 & 0.5165 & 0.5634 \\
 & 4096 & 0.5262 & 0.5168 & 0.5641 \\
\addlinespace[2pt]
ETTh2 & 256 & \textbf{0.4709} & 0.4922 & 0.5322 \\
 & 1024 & 0.4975 & 0.5030 & 0.5278 \\
 & 4096 & 0.5167 & 0.5024 & 0.5329 \\
\addlinespace[2pt]
ETTm1 & 256 & \textbf{0.4689} & 0.5043 & 0.5477 \\
 & 1024 & 0.4864 & 0.5076 & 0.5482 \\
 & 4096 & 0.4857 & 0.5068 & 0.5482 \\
\addlinespace[2pt]
ETTm2 & 256 & 0.4287 & \textbf{0.4259} & 0.4449 \\
 & 1024 & 0.4322 & 0.4433 & 0.4500 \\
 & 4096 & 0.4371 & 0.4342 & 0.4431 \\
\addlinespace[2pt]
electricity & 256 & 0.6715 & \textbf{0.6547} & 0.7137 \\
 & 1024 & 0.6711 & 0.6555 & 0.7121 \\
 & 4096 & 0.6664 & 0.6568 & 0.7155 \\
\addlinespace[2pt]
traffic & 256 & \textbf{0.7874} & 0.8038 & 0.8999 \\
 & 1024 & 0.7886 & 0.8034 & 0.8909 \\
 & 4096 & 0.7877 & 0.8019 & 0.8924 \\
\addlinespace[2pt]
weather & 256 & \textbf{0.2758} & 0.2840 & 0.3103 \\
 & 1024 & 0.2821 & 0.2864 & 0.3139 \\
 & 4096 & 0.2944 & 0.2934 & 0.3208 \\
\addlinespace[2pt]
exchange\_rate & 256 & 0.3599 & 0.2318 & 0.2125 \\
 & 1024 & 0.3582 & 0.2243 & \textbf{0.2111} \\
 & 4096 & 0.3478 & 0.2220 & 0.2123 \\
\addlinespace[2pt]
\bottomrule
\end{tabular}
\end{table}

\begin{table}[!htbp]
\centering
\caption{Full $3\times3$ dual-grid surface, decoder-only: median normalized CRPS across channels, five seeds per cell.  Rows are input vocabularies, columns output vocabularies.  Lower is better; the per-dataset minimum is in bold.}
\label{tab:surface-dec}
\scriptsize
\setlength{\tabcolsep}{4pt}
\begin{tabular}{@{}llccc@{}}
\toprule
Dataset & $V_{\mathrm{in}}$ & $V_{\mathrm{out}}{=}256$ & $V_{\mathrm{out}}{=}1024$ & $V_{\mathrm{out}}{=}4096$ \\
\midrule
ETTh1 & 256 & 0.2615 & \textbf{0.2585} & 0.2825 \\
 & 1024 & 0.2656 & 0.2693 & 0.3063 \\
 & 4096 & 0.2799 & 0.3037 & 0.3669 \\
\addlinespace[2pt]
ETTh2 & 256 & 0.1804 & \textbf{0.1753} & 0.1823 \\
 & 1024 & 0.1843 & 0.1898 & 0.1857 \\
 & 4096 & 0.2009 & 0.1990 & 0.1976 \\
\addlinespace[2pt]
ETTm1 & 256 & 0.1871 & \textbf{0.1835} & 0.1917 \\
 & 1024 & 0.1895 & 0.1861 & 0.1974 \\
 & 4096 & 0.2027 & 0.1966 & 0.2332 \\
\addlinespace[2pt]
ETTm2 & 256 & 0.1376 & 0.1412 & 0.1398 \\
 & 1024 & \textbf{0.1375} & 0.1461 & 0.1543 \\
 & 4096 & 0.1521 & 0.1634 & 0.1642 \\
\addlinespace[2pt]
electricity & 256 & 0.1987 & 0.1794 & 0.1817 \\
 & 1024 & 0.1949 & \textbf{0.1767} & 0.1798 \\
 & 4096 & 0.2076 & 0.1820 & 0.2094 \\
\addlinespace[2pt]
traffic & 256 & 0.2537 & \textbf{0.2474} & 0.2919 \\
 & 1024 & 0.2689 & 0.2630 & 0.2902 \\
 & 4096 & 0.2760 & 0.3004 & 0.3682 \\
\addlinespace[2pt]
weather & 256 & 0.0789 & 0.0704 & 0.1180 \\
 & 1024 & 0.0862 & \textbf{0.0694} & 0.0767 \\
 & 4096 & 0.1192 & 0.0827 & 0.0769 \\
\addlinespace[2pt]
exchange\_rate & 256 & 0.3751 & 0.1434 & 0.1246 \\
 & 1024 & 0.3628 & 0.0910 & 0.0629 \\
 & 4096 & 0.3570 & 0.0840 & \textbf{0.0428} \\
\addlinespace[2pt]
\bottomrule
\end{tabular}
\end{table}

\begin{table}[!htbp]
\centering
\caption{Replication of the small-vocabulary preference ($V{=}1024$ versus $V{=}4096$, scratch training).  Statistic is the seed-mean relative CRPS delta per channel, aggregated to a channel median; the criterion is a channel-cluster bootstrap interval with upper endpoint strictly below zero (10{,}000 replicates, 95\%).  Negative favors the smaller vocabulary.}
\label{tab:p15}
\small
\begin{tabular}{@{}lrrl@{}}
\toprule
Dataset & Channels & Median delta & CI upper ${<}0$ \\
\midrule
traffic & 32 & -20.5\% & yes \\
ETTm1 & 7 & -7.3\% & yes \\
electricity & 32 & -5.8\% & yes \\
weather & 21 & -1.5\% & yes \\
ETTh2 & 7 & -0.5\% & no \\
ETTm2 & 7 & +1.5\% & no \\
exchange\_rate & 8 & +7.7\% & no \\
\bottomrule
\end{tabular}
\end{table}

\begin{table}[!htbp]
\centering
\caption{Multi-step re-evaluation of the same 70 trained weights (no retraining): lookback 96, autoregressive rollout scored at horizons 96, 192, and 336.  Entries are the median relative normalized-CRPS delta of $V{=}1024$ against $V{=}4096$ with a 95\% channel-cluster interval; negative favors the smaller vocabulary.}
\label{tab:h96}
\scriptsize
\setlength{\tabcolsep}{4pt}
\begin{tabular}{@{}lccc@{}}
\toprule
Dataset & horizon 96 & horizon 192 & horizon 336 \\
\midrule
ETTh2 & -1.7 [-3.7, -0.0] & -2.3 [-3.8, +0.4] & -2.5 [-4.0, +0.8] \\
ETTm1 & -7.9 [-11.1, -7.1] & -8.9 [-10.2, -6.6] & -9.2 [-9.9, -6.6] \\
ETTm2 & +1.5 [-2.2, +3.3] & +0.7 [-3.1, +1.5] & -0.4 [-3.2, +0.4] \\
electricity & -13.5 [-16.1, -10.3] & -19.8 [-22.1, -17.7] & -26.3 [-28.2, -24.5] \\
traffic & -25.0 [-28.5, -22.8] & -27.0 [-30.7, -25.5] & -28.9 [-31.6, -27.2] \\
weather & -1.7 [-4.7, -1.5] & -2.7 [-4.3, -1.8] & -2.7 [-4.0, -1.8] \\
exchange\_rate & +9.8 [+7.5, +12.0] & +11.7 [+8.0, +13.3] & +11.7 [+7.7, +15.6] \\
\bottomrule
\end{tabular}
\end{table}

\begin{table*}[!tp]
\centering
\caption{Long-horizon re-evaluation under three scores.  Entries are the median relative change of $V{=}1024$ against $V{=}4096$ in percent (negative favors the coarser output vocabulary); $^{*}$ marks a $95\%$ channel-cluster interval excluding zero.  CRPS scores all $20$ sample paths and is normalized by the train-split mean absolute deviation; MAE and MSE score the per-step sample median as a point forecast and are normalized by the train-split standard deviation.  Within a channel the normalizer is shared by both vocabularies and cancels in the relative change, so the entries below differ because the scores differ, not because the scales do.  All three are computed on the same windows, channels and seeds.}
\label{tab:h96-metrics}
\scriptsize
\setlength{\tabcolsep}{5pt}
\begin{tabular}{@{}lrrrrrrrrr@{}}
\toprule
 & \multicolumn{3}{c}{horizon 96} & \multicolumn{3}{c}{horizon 192} & \multicolumn{3}{c}{horizon 336} \\
\cmidrule(lr){2-4}\cmidrule(lr){5-7}\cmidrule(lr){8-10}
Dataset & CRPS & MAE & MSE & CRPS & MAE & MSE & CRPS & MAE & MSE \\
\midrule
ETTh2 & -1.7$^{*}$ & +0.7$^{*}$ & +0.9$^{*}$ & -2.3 & +0.4$^{*}$ & +0.3 & -2.5 & +0.5$^{*}$ & +0.6 \\
ETTm1 & -7.9$^{*}$ & +0.3 & +0.5 & -8.9$^{*}$ & +0.4 & +0.3 & -9.2$^{*}$ & +0.4 & +0.3 \\
ETTm2 & +1.5 & +0.8$^{*}$ & +1.8$^{*}$ & +0.7 & +0.7 & +1.5$^{*}$ & -0.4 & +0.6$^{*}$ & +1.3$^{*}$ \\
electricity & -13.5$^{*}$ & -13.7$^{*}$ & -29.7$^{*}$ & -19.8$^{*}$ & -20.0$^{*}$ & -40.3$^{*}$ & -26.3$^{*}$ & -29.3$^{*}$ & -50.5$^{*}$ \\
traffic & -25.0$^{*}$ & -22.9$^{*}$ & -35.0$^{*}$ & -27.0$^{*}$ & -24.0$^{*}$ & -35.8$^{*}$ & -28.9$^{*}$ & -24.2$^{*}$ & -35.7$^{*}$ \\
weather & -1.7$^{*}$ & -0.5 & +0.8 & -2.7$^{*}$ & -0.7$^{*}$ & +0.3 & -2.7$^{*}$ & -0.7$^{*}$ & +0.3 \\
exchange\_rate & +9.8$^{*}$ & -0.5 & +0.5 & +11.7$^{*}$ & +0.2 & +2.7$^{*}$ & +11.7$^{*}$ & +1.5$^{*}$ & +3.0$^{*}$ \\
\bottomrule
\end{tabular}
\end{table*}

\begin{table*}[!tp]
\centering
\caption{Input-resolution tolerance of frozen pretrained forecasters outside the Chronos-T5 family: median relative worsening (\%) when the model's input is discretized to $B_{\mathrm{in}}$ bins, against the model's native input on the same channels.  The plateau-then-cliff shape is common to every model; exchange\_rate and weather have no plateau because their native error is already low.}
\label{tab:tolerance}
\scriptsize
\setlength{\tabcolsep}{4pt}
\begin{tabular}{@{}llrrrrr@{}}
\toprule
Model & Dataset & $B_{\mathrm{in}}{=}8$ & $B_{\mathrm{in}}{=}64$ & $B_{\mathrm{in}}{=}256$ & $B_{\mathrm{in}}{=}512$ & $B_{\mathrm{in}}{=}1024$ \\
\midrule
chronos\_2 & ETTh1 & +646.9 & +17.0 & +0.7 & +0.4 & +0.2 \\
 & ETTh2 & +1653.8 & +142.0 & +8.3 & +1.6 & -0.1 \\
 & ETTm1 & +987.4 & +55.5 & +11.1 & +3.0 & +0.4 \\
 & ETTm2 & +2394.1 & +237.6 & +26.0 & +4.3 & +1.2 \\
 & electricity & +2739.9 & +168.5 & +12.5 & +2.7 & +0.6 \\
 & traffic & +1000.7 & +36.2 & +2.3 & +1.0 & +0.3 \\
 & weather & +16805.6 & +2193.8 & +361.9 & +134.2 & +108.6 \\
 & exchange\_rate & +33844.9 & +6670.2 & +746.0 & +368.8 & +122.6 \\
\addlinespace[2pt]
chronos\_bolt\_base & ETTh1 & +558.0 & +11.6 & +0.8 & +0.2 & +0.1 \\
 & ETTh2 & +1424.9 & +126.8 & +8.4 & +2.1 & +0.1 \\
 & ETTm1 & +928.2 & +45.4 & +10.5 & +0.6 & +0.0 \\
 & ETTm2 & +2095.6 & +222.7 & +20.3 & +3.1 & +0.8 \\
 & electricity & +2423.4 & +137.0 & +12.3 & +2.9 & +0.7 \\
 & traffic & +850.6 & +29.8 & +2.6 & +1.0 & +0.2 \\
 & weather & +12667.8 & +1821.0 & +290.9 & +106.7 & +99.3 \\
 & exchange\_rate & +29531.4 & +5906.5 & +652.0 & +354.4 & +116.1 \\
\addlinespace[2pt]
chronos\_bolt\_small & ETTh1 & +544.4 & +10.7 & +0.8 & +0.2 & +0.1 \\
 & ETTh2 & +1413.2 & +123.9 & +8.2 & +2.3 & +0.3 \\
 & ETTm1 & +938.5 & +42.1 & +11.4 & +3.2 & +0.4 \\
 & ETTm2 & +2075.4 & +228.0 & +18.8 & +2.9 & +0.8 \\
 & electricity & +2285.2 & +117.4 & +9.6 & +2.2 & +0.5 \\
 & traffic & +784.2 & +24.7 & +1.9 & +0.6 & +0.1 \\
 & weather & +12288.7 & +1758.8 & +277.6 & +116.5 & +111.8 \\
 & exchange\_rate & +29321.0 & +5823.9 & +645.1 & +350.3 & +112.7 \\
\addlinespace[2pt]
moirai\_1\_1\_R\_large & ETTh1 & +623.9 & +18.4 & +0.4 & +0.2 & -0.6 \\
 & ETTh2 & +1359.6 & +144.5 & +9.4 & +1.6 & +0.0 \\
 & ETTm1 & +960.9 & +60.0 & +11.9 & +0.0 & -0.2 \\
 & ETTm2 & +2075.4 & +238.6 & +26.9 & +6.0 & +2.4 \\
 & electricity & +1754.9 & +101.2 & +9.3 & +2.4 & +0.9 \\
 & traffic & +875.0 & +39.0 & +4.2 & +0.5 & -0.8 \\
 & weather & +16689.1 & +2544.4 & +439.8 & +166.6 & +138.5 \\
 & exchange\_rate & +30345.4 & +6084.5 & +679.8 & +415.4 & +140.4 \\
\addlinespace[2pt]
timesfm\_2\_0\_500m & ETTh1 & +564.2 & +11.9 & +0.8 & +0.2 & +0.0 \\
 & ETTh2 & +1403.2 & +130.0 & +6.8 & +1.8 & +0.3 \\
 & ETTm1 & +919.9 & +40.8 & +9.6 & +4.2 & +1.0 \\
 & ETTm2 & +2072.7 & +220.1 & +19.1 & +2.9 & +1.1 \\
 & electricity & +2406.2 & +143.7 & +14.7 & +4.3 & +1.1 \\
 & traffic & +845.9 & +33.0 & +3.6 & +1.1 & +0.4 \\
 & weather & +14965.0 & +2203.3 & +348.3 & +204.1 & +197.1 \\
 & exchange\_rate & +29340.5 & +5758.1 & +621.6 & +360.4 & +129.5 \\
\addlinespace[2pt]
\bottomrule
\end{tabular}
\end{table*}

\begin{table*}[!tp]
\centering
\caption{Input-resolution tolerance of the frozen Chronos-T5 family, completing the nine-model set whose remaining five members appear in Table~\ref{tab:tolerance}.  Entries use the same statistic as that table: the ratio of the channel-median normalized CRPS at $B_{\mathrm{in}}$ bins to the channel-median at the model's native input, minus one, in percent.  Channel counts are 7 (ETT), 8 (exchange\_rate), 21 (weather), 32 (electricity, traffic).}
\label{tab:tolerance-t5}
\scriptsize
\setlength{\tabcolsep}{4pt}
\begin{tabular}{@{}llrrrrr@{}}
\toprule
Model & Dataset & $B_{\mathrm{in}}{=}8$ & $B_{\mathrm{in}}{=}64$ & $B_{\mathrm{in}}{=}256$ & $B_{\mathrm{in}}{=}512$ & $B_{\mathrm{in}}{=}1024$ \\
\midrule
chronos-t5-tiny & ETTh1 & +172.7 & +35.1 & +4.4 & +1.3 & +0.6 \\
 & ETTh2 & +268.8 & +177.5 & +66.4 & +11.1 & +4.5 \\
 & ETTm1 & +268.3 & +81.0 & +17.7 & +3.4 & -0.1 \\
 & ETTm2 & +272.4 & +245.3 & +57.8 & +14.7 & +5.1 \\
 & electricity & +589.9 & +194.6 & +54.5 & +32.9 & +22.8 \\
 & traffic & +464.0 & +85.9 & +24.3 & +11.0 & +4.9 \\
 & weather & +966.3 & +775.6 & +156.9 & +39.0 & +4.7 \\
 & exchange\_rate & +287.0 & +398.3 & +262.0 & +166.3 & +57.6 \\
\addlinespace[2pt]
chronos-t5-small & ETTh1 & +193.1 & +33.8 & +5.0 & +1.5 & +0.9 \\
 & ETTh2 & +280.7 & +187.3 & +27.3 & +9.4 & +3.3 \\
 & ETTm1 & +282.2 & +73.3 & +16.5 & +1.5 & +0.1 \\
 & ETTm2 & +280.5 & +247.3 & +39.1 & +8.2 & +2.1 \\
 & electricity & +673.6 & +218.9 & +48.4 & +20.6 & +11.0 \\
 & traffic & +502.9 & +84.1 & +16.1 & +7.3 & +4.0 \\
 & weather & +1019.0 & +786.6 & +165.7 & +46.6 & +6.6 \\
 & exchange\_rate & +279.6 & +367.8 & +253.6 & +150.6 & +52.4 \\
\addlinespace[2pt]
chronos-t5-base & ETTh1 & +194.3 & +30.7 & +3.3 & +0.3 & +0.2 \\
 & ETTh2 & +291.0 & +174.6 & +29.5 & +9.6 & +5.1 \\
 & ETTm1 & +281.8 & +70.0 & +13.0 & +1.8 & +0.6 \\
 & ETTm2 & +278.7 & +242.3 & +38.1 & +8.2 & +1.4 \\
 & electricity & +703.9 & +238.2 & +47.4 & +17.2 & +8.3 \\
 & traffic & +508.8 & +82.3 & +15.3 & +8.1 & +4.3 \\
 & weather & +1048.1 & +802.9 & +169.3 & +47.5 & +6.5 \\
 & exchange\_rate & +282.2 & +363.9 & +256.0 & +143.1 & +55.0 \\
\addlinespace[2pt]
chronos-t5-large & ETTh1 & +197.9 & +31.2 & +2.9 & +1.2 & +1.1 \\
 & ETTh2 & +294.0 & +176.1 & +29.3 & +11.0 & +4.7 \\
 & ETTm1 & +280.1 & +69.5 & +14.3 & +1.6 & +0.3 \\
 & ETTm2 & +272.2 & +236.4 & +36.8 & +6.4 & +1.3 \\
 & electricity & +711.2 & +238.9 & +47.1 & +17.6 & +8.6 \\
 & traffic & +517.2 & +81.3 & +15.2 & +6.8 & +4.8 \\
 & weather & +1051.4 & +801.5 & +171.5 & +50.6 & +8.0 \\
 & exchange\_rate & +286.5 & +372.4 & +259.6 & +151.7 & +52.0 \\
\bottomrule
\end{tabular}
\end{table*}

\paragraph{Two channel-level tolerance statistics.}
Tables~\ref{tab:tolerance} and~\ref{tab:tolerance-t5} both report the
ratio of channel medians, $\mathrm{med}_c\,e_c(B_{\mathrm{in}})/
\mathrm{med}_c\,e_c(\mathrm{native})-1$, where $e_c$ is the normalized
CRPS of channel $c$; this makes the two halves of the nine-model set
directly comparable and is the statistic behind the range quoted in the
main text at $B_{\mathrm{in}}{=}8$.  The plateau and
cliff criteria specified in advance (artifacts \texttt{p14a},
\texttt{p14b}) instead use the channel median of the per-channel
relative worsening, $\mathrm{med}_c\{e_c(B_{\mathrm{in}})/
e_c(\mathrm{native})-1\}$, and it is that statistic the main text quotes
for the plateau of Chronos-T5-tiny.  The two agree closely in the cliff
regime and can separate on the plateau, where per-channel ratios are
small and heterogeneous: at Chronos-T5-tiny on ETTh1, the cliff value at
$B_{\mathrm{in}}{=}8$ is $+172.7\%$ against $+173.2\%$, while the
plateau value at $B_{\mathrm{in}}{=}256$ is $+4.4\%$ against the
prespecified statistic's $+7.0\%$ (bootstrap $95\%$ interval
$[+4.4\%,+21.2\%]$, seven channels).  Neither reading changes the
input-tolerance conclusion, which is stated on the prespecified
statistic only.

\paragraph{Label-budget intervention.}
Table~\ref{tab:p20} gives the per-dataset results behind the
intervention of the main text: the change $\Delta S$ in the fine-output
penalty $S=\log\mathrm{CRPS}(4096)-\log\mathrm{CRPS}(256)$ when
supervision is densified from the final position (one label per window)
to every position (${\approx}127$ labels per window), on the
decoder-only model at $V_{\mathrm{in}}{=}256$, five seeds per cell.
Negative $\Delta S$ means the penalty shrinks, the predicted direction.
Channel-cluster paired bootstrap, 10{,}000 replicates, 95\%.

\begin{table}[!htbp]
\centering
\caption{Dense-supervision intervention: per-dataset $\Delta S$ with 95\%
cluster CIs, and the CRPS-optimal $V_{\mathrm{out}}$ under sparse
(final-position) and dense (all-position) supervision.  The $V^*$
columns are computed within the masking runs; where the factorial's
near-ties fall inside seed variation (electricity: $1.3\%$ gap,
Table~\ref{tab:surface-dec}), the argmin can differ from the factorial
table.}
\label{tab:p20}
\scriptsize
\setlength{\tabcolsep}{4pt}
\begin{tabular}{@{}lrrrcc@{}}
\toprule
Dataset & Ch. & $\Delta S$ & 95\% CI & $V^*$ sparse & $V^*$ dense \\
\midrule
traffic & 32 & $-0.131$ & $[-0.171,-0.080]$ & 1024 & 1024 \\
ETTm2 & 7 & $-0.089$ & $[-0.175,-0.028]$ & 1024 & 4096 \\
ETTh2 & 7 & $-0.042$ & $[-0.118,+0.012]$ & 1024 & 4096 \\
exchange\_rate & 8 & $-0.031$ & $[-0.062,-0.011]$ & 4096 & 4096 \\
weather & 21 & $-0.031$ & $[-0.161,+0.014]$ & 1024 & 4096 \\
electricity & 32 & $-0.028$ & $[-0.044,+0.002]$ & 4096 & 4096 \\
ETTh1 & 7 & $+0.005$ & $[-0.017,+0.027]$ & 1024 & 1024 \\
ETTm1 & 7 & $+0.027$ & $[+0.008,+0.039]$ & 1024 & 1024 \\
\bottomrule
\end{tabular}
\end{table}

\section{Full Limitations}\label{app:limitations}

The main theorem is one-step and i.i.d.: it prices a single
context--target draw, and dependent trajectories enter only through
the $q$-thinned estimator of Section~\ref{app:proofs}, whose
proposition carries an explicit coupling remainder and asserts
nothing about full-sample dependent estimators.  The clean exponent
$\Bstar\asymp n^{1/(d+2s)}$ requires regular variation or a two-sided
power envelope; a bare limit exponent is not enough, and for
arbitrary occupancy patterns the bound itself, not the power law,
should be minimized.

The add-$\alpha$ theorem is an estimator-level statement.  Fixed
per-cell prior mass is not identified in trained heads
(Section~\ref{app:extra}), and under shared representations the
theorem's per-context label count has no identified counterpart, so
hypotheses~(i)--(iii) of the main text are hypotheses under test, not
corollaries.  The ratio of input-token occurrences to labels counts
tokens; the thinning ratio that would convert it into a ratio of
effective samples is not quantified.  Dense supervision changes the
output-side cost, but label count is not established as the cause:
one dataset moves significantly against the hypothesis (ETTm1, penalty
growing $2.7\%$; Table~\ref{tab:p20}), shorter histories, correlated
targets, changed gradient paths and capacity-by-supervision
interactions are not excluded, and the data-scale control of
Section~\ref{app:extra} does not support a sample-count reading.

Three vocabulary sizes test the direction of an effect, not the
square-root form of Theorem~\ref{thm:TO1}; on four encoder--decoder
datasets the best tested output vocabulary sits at the 256 edge of the
grid, so the optimum is not bracketed.  Which regime of
Proposition~\ref{prop:lower-lipschitz} applies to a given dataset is
not estimated, since that requires Lipschitz constants we do not
measure.  Corollary~\ref{cor:C1} covers fixed or slowly varying
truncation radii and not polynomially growing ones, and we do not show
that tails explain the exchange\_rate reversal.
Corollary~\ref{cor:memory} bounds the memory-truncation error and gives
no method for choosing the context length.  Naive and matched
continuous-output baselines are absent, and the ETT datasets come from
two physical sources, so the eight datasets are fewer than eight
independent replications.

Only our scratch models ($3.3$--$5.3$M parameters) expose an
independent output vocabulary, so the output-side conclusion carries
a scale ceiling.  The input side reaches pretrained-forecaster scale
only at
inference, on frozen models: input discretization shows tolerance to
coarser inputs, and only retraining could show that a vocabulary
itself is oversized.

\section{Fixed-Contrast Tests, Prior-Mass Diagnostic, and Data-Scale Control}\label{app:extra}

This section reports three analyses that sharpen the reading of the
main experiments.  None changes a measurement of those experiments.  The
first gives the tests attached to the main-text factorial table; the second and third
bound the neural interpretation of Theorem~\ref{thm:TO1} and
Corollary~\ref{cor:twosided}.

\subsection{Fixed-contrast tests for the factorial}
\label{app:extra-contrasts}

The fixed contrasts of Section~\ref{app:tables} compare coarse cells
with the fine--fine cell $(4096,4096)$ and therefore move the input and
the output grid together.  The main-text factorial table instead
reports three fixed
contrasts per dataset and architecture, none reselected inside the
bootstrap: two output-only contrasts at $V_{\mathrm{in}}{=}256$,
$(256,256)$ and $(256,1024)$ each against $(256,4096)$, and one
input-only contrast at $V_{\mathrm{out}}{=}1024$, $(4096,1024)$ against
$(256,1024)$.  The interval procedure is that of
Section~\ref{app:tables}: seeds are averaged per channel, channels
are resampled ($10{,}000$ replicates, common index matrix, percentile
endpoints).  Benjamini--Hochberg adjustment at level $0.05$ covers the
$24$ tests of each architecture.  Recomputing the contrasts of Section~\ref{app:tables} with the same
code reproduces their archived values to within
$2\times10^{-15}$.

Table~\ref{tab:fixed-contrasts} lists all $48$ contrasts.  A coarser
output is significantly better than $(256,4096)$ on six of eight
datasets for the encoder--decoder (ETTh1, ETTh2, ETTm1, ETTm2,
electricity, traffic; all six survive adjustment) and on two of eight
for the decoder-only model (ETTh1, traffic; only traffic survives
adjustment).  Exchange\_rate reverses significantly in both architectures and in
both output contrasts.  The ETT datasets have seven channels each, so
the bootstrap distribution of a channel median is discrete: several
intervals are asymmetric, some point estimates sit on an endpoint, and
$p$-values repeat across contrasts of one dataset.  These are
properties of the protocol, not computational errors.
Figure~\ref{fig:evidence} collects direction and significance across
the evidence families of the main paper.

\begin{figure}[!htbp]
\centering
\includegraphics[width=0.9\columnwidth]{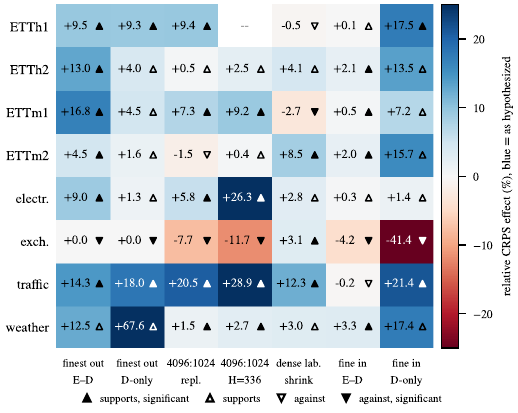}
\caption{Direction and significance across evidence families
(relative CRPS effect, \%); blue/up = as hypothesized, filled =
bootstrap CI excludes zero (unadjusted).
Columns: excess of the finest output grid over the row best, marked by
the output-only tests of Table~\ref{tab:p18} (filled up: a coarser
output is significantly better; filled down: significantly worse);
4096-vs-1024 replication (ETTh1: pilot holdout) and 336-step rollout;
dense-label shrink (Table~\ref{tab:masking}); input-refinement cost
with the intervals of Table~\ref{tab:p18}.}
\label{fig:evidence}
\end{figure}

\begin{table*}[!tp]
\centering
\caption{All fixed contrasts behind the main-text factorial table:
median relative normalized-CRPS difference in percent with its $95\%$
channel-cluster interval.  Output-only columns: negative = the coarser
output is better.  Input-only column: positive = the coarse input is
better.  $^{*}$ = interval excludes zero; $^{**}$ = also significant
after Benjamini--Hochberg adjustment over the $24$ tests of that
architecture.}
\label{tab:fixed-contrasts}
\scriptsize
\setlength{\tabcolsep}{5pt}
\begin{tabular}{@{}llccc@{}}
\toprule
 & & \multicolumn{2}{c}{Output-only, $V_{\mathrm{in}}{=}256$, against $(256,4096)$} & Input-only, $V_{\mathrm{out}}{=}1024$ \\
\cmidrule(lr){3-4}\cmidrule(l){5-5}
Architecture & Dataset & $(256,256)$ & $(256,1024)$ & $(4096,1024)$ against $(256,1024)$ \\
\midrule
Encoder--decoder & ETTh1 & $-7.2$ [$-14.7$, $+20.8$] & $-8.7$ [$-11.7$, $-5.7$]$^{**}$ & $+0.1$ [$-0.2$, $+0.4$] \\
 & ETTh2 & $-11.5$ [$-48.6$, $-1.2$]$^{**}$ & $-7.5$ [$-14.2$, $-3.3$]$^{**}$ & $+2.1$ [$+1.2$, $+8.5$]$^{**}$ \\
 & ETTm1 & $-14.4$ [$-18.7$, $+17.1$] & $-7.9$ [$-12.2$, $-3.3$]$^{**}$ & $+0.5$ [$+0.1$, $+0.5$]$^{**}$ \\
 & ETTm2 & $-3.6$ [$-49.7$, $-0.9$]$^{**}$ & $-4.3$ [$-21.5$, $+0.3$] & $+2.0$ [$+2.0$, $+13.7$]$^{**}$ \\
 & electricity & $-5.9$ [$-8.9$, $-2.5$]$^{**}$ & $-8.3$ [$-10.8$, $-4.7$]$^{**}$ & $+0.3$ [$-0.7$, $+0.9$] \\
 & traffic & $-12.5$ [$-16.7$, $-9.3$]$^{**}$ & $-10.7$ [$-14.7$, $-7.5$]$^{**}$ & $-0.2$ [$-0.8$, $+0.9$] \\
 & weather & $-11.1$ [$-12.6$, $+10.0$] & $-8.5$ [$-10.3$, $+8.6$] & $+3.3$ [$+0.2$, $+9.3$]$^{**}$ \\
 & exchange\_rate & $+69.3$ [$+51.6$, $+116.8$]$^{**}$ & $+9.1$ [$+6.5$, $+11.2$]$^{**}$ & $-4.2$ [$-4.8$, $-3.6$]$^{**}$ \\
\addlinespace[3pt]
Decoder-only & ETTh1 & $-7.4$ [$-8.5$, $+2.4$] & $-8.5$ [$-9.0$, $-1.9$]$^{*}$ & $+17.5$ [$+0.9$, $+17.5$]$^{**}$ \\
 & ETTh2 & $-1.0$ [$-4.3$, $+14.9$] & $-3.8$ [$-5.6$, $+5.5$] & $+13.5$ [$-3.2$, $+13.5$] \\
 & ETTm1 & $-2.4$ [$-6.6$, $+9.9$] & $-4.3$ [$-5.6$, $+2.7$] & $+7.2$ [$-1.2$, $+17.0$] \\
 & ETTm2 & $-1.6$ [$-3.0$, $+21.9$] & $+1.0$ [$-5.0$, $+1.6$] & $+15.7$ [$-12.2$, $+18.4$] \\
 & electricity & $+9.4$ [$-2.4$, $+17.5$] & $-1.3$ [$-10.7$, $+2.0$] & $+1.4$ [$-3.1$, $+23.6$] \\
 & traffic & $-13.1$ [$-15.9$, $-7.5$]$^{**}$ & $-15.2$ [$-18.9$, $-10.1$]$^{**}$ & $+21.4$ [$+9.2$, $+34.9$]$^{**}$ \\
 & weather & $-33.2$ [$-34.2$, $+41.0$] & $-40.3$ [$-41.0$, $+4.4$] & $+17.4$ [$-36.9$, $+39.5$] \\
 & exchange\_rate & $+201.0$ [$+176.3$, $+308.6$]$^{**}$ & $+15.1$ [$+11.1$, $+21.9$]$^{**}$ & $-41.4$ [$-45.9$, $-33.3$]$^{**}$ \\
\bottomrule
\end{tabular}

\end{table*}

\subsection{Residual prior mass in trained heads}
\label{app:extra-prior}

Theorem~\ref{thm:TO1} prices output resolution for estimators that
keep a fixed prior mass $\alpha$ on every output cell.  To ask whether
a trained softmax head behaves that way, we train the decoder-only
recipe of Section~\ref{app:tables} on a synthetic AR(1) process
(coefficient $0.6$) whose conditional law is known, at
$V_{\mathrm{in}}{=}256$ and $V_{\mathrm{out}}\in\{256,1024,4096\}$,
five seeds per cell.  The measured quantity is the \emph{far mass}
$F$: the model probability summed over output cells whose true
conditional probability is below $10^{-6}$, averaged over test
windows.  A fixed per-cell prior makes $F$ grow in proportion to the
vocabulary; a prior of fixed total mass keeps it flat.  The reading
rule was fixed before the runs: fit the slope $b$ of $\log F$ on
$\log V_{\mathrm{out}}$ with an interval from resampling seeds; a lower
endpoint above $0.5$ reads as consistent with a per-cell prior, an
upper endpoint below $0.25$ as consistent with a fixed-total prior,
and anything else as indistinguishable.

\begin{table}[!htbp]
\centering
\caption{Far mass $F$ of trained heads on a synthetic AR(1) process
(seed means) and its log--log slope in the output vocabulary.  All
three configurations fall in the pre-specified ``indistinguishable''
band.}
\label{tab:far-mass}
\scriptsize
\setlength{\tabcolsep}{3pt}
\begin{tabular}{@{}lcccc@{}}
\toprule
Supervision, updates & $V{=}256$ & $1024$ & $4096$ & slope $b$ [$95\%$] \\
\midrule
last position, 1{,}200 & $0.0032$ & $0.0057$ & $0.0111$ & $0.45$ [$0.41$, $0.49$] \\
every position, 1{,}200 & $0.0003$ & $0.0005$ & $0.0010$ & $0.42$ [$0.34$, $0.48$] \\
last position, 4{,}800 & $0.0018$ & $0.0042$ & $0.0083$ & $0.55$ [$0.46$, $0.73$] \\
\bottomrule
\end{tabular}
\end{table}

Table~\ref{tab:far-mass} gives the result.  In all three
configurations the interval excludes both zero and one: the far mass
grows with the output vocabulary, which is the quantity
Theorem~\ref{thm:TO1}'s penalty depends on, but more slowly than the
proportional growth a fixed $\alpha$ implies.  The theorem is
therefore not established as a mechanistic description of trained
heads.  As a descriptive proxy, inverting the add-$\alpha$ formula for
$F$ gives $\widehat\alpha=0.70$, $0.30$, $0.14$ at
$V_{\mathrm{out}}=256$, $1024$, $4096$ (last-position supervision,
1{,}200 updates): the implied pseudocount is not stable across
vocabularies.

Three qualifications apply.  The intervals resample training seeds
only and are conditional on one synthetic series and one set of test
windows.  The proxy $\widehat\alpha$ uses the total number of label
presentations during training as $m$, whereas the theorem's $m$ counts
labels within one context; it is a fixed-definition descriptive
quantity, not a measurement of an identified prior parameter.  Cells
below the threshold have small but nonzero true probability, and model
error is not decomposed into a prior and a non-prior part.

\subsection{A data-scale control}
\label{app:extra-datascale}

Corollary~\ref{cor:twosided}, read as a hypothesis about trained
networks, suggests that more training data should favor larger
vocabularies.  An earlier control, on the scratch family
of the ETTh1 pilot, compares tied vocabularies $V{=}64$ and $V{=}1024$
when the training pool is the full set of windows and when it is
one sixteenth of it.  The gap is the channel median of the relative
CRPS excess of $V{=}64$ over $V{=}1024$; the hypothesis is that the gap
is larger with the full pool, and the criterion is a $95\%$
channel-cluster interval of the difference lying strictly above zero.

\begin{table}[!htbp]
\centering
\caption{Data-scale control: relative CRPS excess of $V{=}64$ over
$V{=}1024$ (tied vocabularies) with a $1/16$ and with the full
training pool, and the change in percentage points with its $95\%$
interval.  The hypothesis predicts a positive change.}
\label{tab:datascale}
\scriptsize
\setlength{\tabcolsep}{4pt}
\begin{tabular}{@{}lrrrrc@{}}
\toprule
Dataset & Ch. & $1/16$ pool & full pool & change & $95\%$ CI \\
\midrule
ETTh1 & 7 & $7.7\%$ & $8.4\%$ & $+0.7$ & $[-0.9,+1.1]$ \\
ETTm1 & 7 & $10.0\%$ & $10.1\%$ & $+0.1$ & $[-0.5,+0.4]$ \\
ETTh2 & 7 & $13.3\%$ & $11.3\%$ & $-2.0$ & $[-2.6,-1.2]$ \\
ETTm2 & 7 & $13.1\%$ & $12.1\%$ & $-1.0$ & $[-1.7,+2.8]$ \\
exchange\_rate & 8 & $73.6\%$ & $73.4\%$ & $-0.2$ & $[-4.3,+1.6]$ \\
electricity & 32 & $19.6\%$ & $18.8\%$ & $-0.8$ & $[-1.3,+0.3]$ \\
weather & 21 & $10.2\%$ & $10.3\%$ & $+0.2$ & $[-2.2,+4.6]$ \\
traffic & 32 & $3.0\%$ & $3.5\%$ & $+0.5$ & $[-0.1,+0.8]$ \\
\bottomrule
\end{tabular}
\end{table}

Table~\ref{tab:datascale} reports all eight datasets.  None meets the
criterion: four point estimates move in the hypothesized direction and
four against it, and ETTh2 moves significantly against it.  Two
features of the design limit what this shows.  The number of updates
is fixed, so the number of label presentations does not grow with the
pool; what grows is the set of distinct windows available for
sampling.  And the vocabularies are tied, so input and output
resolution change together, at only two sizes.  We therefore report
this as a related control that does not support the sample-count
reading, not as a test of how the best output vocabulary scales with
the label count.

\fi

\end{document}